\documentclass[sigplan,10pt,nonacm]{acmart}
\renewcommand\footnotetextcopyrightpermission[1]{}
\AtBeginDocument{%
  }

\usepackage[dvipsnames]{xcolor}
\usepackage{subcaption}

\usepackage{etoolbox}

\makeatletter
\patchcmd{\@typeset@author@bx}
  {\def\and{\par}}
  {\def\and{\unskip,\space}}
  {}
  {\PackageWarning{authorlayout}{Patch failed}}
\makeatother

\begin{document}

\title{CARVE: Efficient Cache-Fused RAG with Task-Aware Recomputation and KV-Scaling}

\settopmatter{authorsperrow=1}

\author{Yanting Chen, Shijie Yu, Leyi Yang, Honyi Li, Sen Liu, Jie Wu}
\authornote{Corresponding author: Jie Wu.}

\affiliation{%
  \institution{Fudan University}
  \country{}
}

\renewcommand{\shortauthors}{Chen et al.}

\begin{abstract}
Retrieval-augmented generation (RAG) improves LLM generation quality by incorporating retrieved context into prompts. However, full-prompt prefill, which processes the complete RAG prompt, becomes increasingly expensive as the retrieved context grows, increasing time-to-first-token (TTFT). Existing systems reduce this cost by prefilling retrieved chunks independently and stitching their cached KV states at request time, but this omits cross-chunk interactions. Recent systems partially repair these interactions through \emph{token-level selective recomputation}, recomputing a subset of token positions while reusing the remaining cached KV states. However, such position-wise selection may miss task-relevant cross-chunk interactions. It can also fragment coherent context, while reused content can distract generation.

To address these limitations, we present \textbf{CARVE}, a KV-cache reuse system that performs task-aware cross-chunk repair at chunk-pair granularity. CARVE uses \emph{Entity-Linked Planner}, which consists of an offline entity--chunk graph and an online query-conditioned planner, to identify and recompute task-relevant repair pairs, while \emph{Position-Aware KV Scaling} is leveraged to scale reused VALUE vectors to reduce the distracting influence of reused content on generation. Chunk reordering and pipelined execution further reduce serving overhead. Across three datasets and five models, CARVE improves F1 over CacheBlend by 4.1 points on average at a comparable recomputation ratio and achieves an 8.71--62.31$\times$ TTFT speedup over full-prompt prefill.

\end{abstract}



\settopmatter{printfolios=true}

\maketitle

\section{Introduction}
\label{sec:intro}
Retrieval-Augmented Generation (RAG) is widely used to incorporate external knowledge into LLM inference, improving factuality and supporting domain-specific knowledge without model retraining~\cite{lewis2020rag,gao2023rag}. However, the prompt length increases when the retrieved context is included.
Under \emph{full-prompt prefill}, the model processes the complete RAG prompt before decoding begins. Longer prompts, therefore, increase time-to-first-token (TTFT), a key user-perceived latency metric~\cite{shen2024towards,zhong2024distserve}.

Recent systems reduce this prefill overhead by reusing the KV caches of retrieved chunks across requests~\cite{gim2024promptcache,lu2024turborag,hu2024epic,yao2025cacheblend,teng2025infoflow}.
Cutting-edge methods~\cite{gim2024promptcache,lu2024turborag,hu2024epic} implement \emph{stitched-cache reuse} by independently prefilling each chunk offline, which we refer to as \emph{isolated prefill}, and storing the resulting KV cache. At request time, they concatenate the KV caches of each retrieved chunk for decoding.
However, because isolated prefill processes each chunk without the others, it omits cross-chunk interactions and can degrade task performance~\cite{yao2025cacheblend}.

The state-of-the-art solutions further mitigate this information loss through partial recomputation~\cite{yao2025cacheblend,teng2025infoflow}. They use runtime model-internal signals, such as attention scores, to select \emph{a subset of token positions} for recomputation (i.e., \emph{token-level selective recomputation}), updating their KV states while reusing the cached KV states at the remaining positions.
By recomputing only selected positions, these methods partially restore missing cross-chunk interactions while reducing prefill compute relative to full-prompt prefill.

Effective selective recomputation requires two conditions. First, recomputation targets should be task-relevant, yet existing token-level methods may select targets that do not align with task-relevant content~\cite{wang2026prophetkv}. Second, repair should determine which cross-chunk interactions are worth repairing. This decision is inherently pairwise, whereas token-level selection is unary: recomputing a selected token repairs its interactions with the entire causal prefix. This leaves a fundamental gap, i.e., \emph{interaction-selection gap}, in selective recomputation: prevailing methods do not jointly address task relevance and pairwise selection.



Beyond this gap, token-level selective recomputation exhibits two additional limitations. Firstly, retrieved chunks typically contain coherent spans of context, whereas token-level selection probably chooses isolated positions across the context without preserving their semantic information. This can leave task-relevant context only partially repaired and, consequently, degrade the quality of the model's output, called \textbf{semantic fragmentation}. In our HotpotQA analysis (\S\ref{sec:fragment}), repairing the complete supporting context raises F1 from 19.7 to 34.7, 10.4 points higher than token-level recomputation at a comparable recomputation ratio.
These results show that effective repair requires preserving semantically coherent context rather than simply increasing the recomputation ratio.


Secondly, content at positions not selected for recomputation can distract the model during inference. We refer to this failure as \textbf{distractor leakage}. In our HotpotQA analysis, 28.7\% of questions produce incorrect answers that match content outside the recomputed positions. Recomputing these distractor positions substantially reduces such incorrect answers, indicating that content reused without recomputation contributes substantially to these failures. However, directly targeting distractors is not a practical solution: they are difficult to identify before inference.


To address the interaction-selection gap and the two limitations above, our analysis yields three insights for effective cache repair. First, tokens within the same chunk exhibit consistent cross-chunk attention patterns, while interaction strength varies across chunk pairs, making chunk pairs a natural repair granularity that preserves coherent semantic context (\S\ref{sec:insight-chunk-pair}). 
Second, entity structure provides a lightweight semantic signal for identifying task-relevant cross-chunk relations: query entities help locate relevant chunks, while shared entities connect them to related chunks (\S\ref{sec:insight-signal-space}).
Third, we find that isolated prefill assigns greater relative attention weight to within-chunk content than full-prompt prefill, and this difference varies systematically with chunk position. The chunk-to-prefix length ratio tracks this position-dependent pattern, providing a lightweight signal for mitigating distractor leakage (\S\ref{sec:insight-scaling}).

Building on these insights, we design \textbf{CARVE}, a RAG KV-cache reuse system that repairs task-relevant cross-chunk interactions at the chunk-pair granularity. CARVE leverages \emph{Entity- Linked
Planner} which combines an offline entity--chunk graph and a query-conditioned planner at request time, to identify chunk pairs for repair. Repairing at the chunk-pair granularity preserves coherent context within each chunk.
For content whose KV cache is reused without recomputation, CARVE applies \emph{Position-Aware KV Scaling}, which scales the reused VALUE vectors in KV cache according to the chunk-to-prefix length ratio to reduce residual distractor influence. Finally, CARVE reduces runtime overhead via chunk reordering and pipelines. The former minimizes downstream FFN recomputation, and the latter overlaps request preparation and KV-cache transfer with GPU execution.

We implement CARVE as a request-time prefill path in vLLM~\cite{kwon2023vllm}, with paged-cache writeback while leaving the standard decode path unchanged.
Unlike existing token-level selective recomputation systems, CARVE explicitly plans query-conditioned cross-chunk repair at the chunk-pair granularity and mitigates distractor leakage without additional recomputation.




In summary, this paper makes the following contributions:

\begin{itemize}
    \item We characterize the limitations of token-level selective recomputation for RAG cache reuse. Existing methods do not explicitly determine which cross-chunk interactions are relevant to the current task, and further suffer from two failure modes: \emph{semantic fragmentation}, which breaks coherent task-relevant context, and \emph{distractor leakage}, where content reused without recomputation distracts generation.

    \item We propose \emph{Cross-Chunk Interaction Repair} with a query-conditioned \emph{Entity-Linked Planner} to identify task-relevant chunk pairs. CARVE then performs repair at the chunk-pair granularity to preserve coherent semantic context, addressing \emph{semantic fragmentation}.

    \item We introduce \emph{Position-Aware KV Scaling}, which uses the chunk-to-prefix length ratio as a lightweight posi-tion-dependent signal to scale reused VALUE vectors in KV cache. This mitigates \emph{distractor leakage} without additional recomputation.

    \item We develop an efficient runtime that combines chunk reordering with two pipelining mechanisms to reduce FFN recomputation and GPU idle time. Across 15 data-set-model combinations, CARVE improves TTFT by 8.71--62.31$\times$ relative to full-prompt prefill while maintaining competitive generation quality and lower latency than existing cache-reuse methods.

\end{itemize}

\section{Background \& Motivation}
\label{sec:background}







\subsection{RAG and KV-Cache Prefill}

RAG enhances LLMs with domain-specific and external knowledge by retrieving relevant text chunks from a knowledge base and concatenating them with the user query as input context~\cite{lewis2020rag}. However, the retrieved chunks substantially increase the input length, introducing considerable overhead.

This overhead primarily arises during \emph{prefill}, when the model processes the entire input prompt before autoregressive \emph{decoding} begins.
Under causal self-attention, each token attends only to itself and preceding tokens. The model stores the resulting per-layer KEY ($K$) and VALUE ($V$) vectors as a KV-Cache, which is reused during decoding to avoid recomputing previously processed tokens~\cite{pope2023efficiently}.
In RAG serving, the enlarged input prompt increases the time required to construct the KV cache during prefill, thereby prolonging time-to-first-token (TTFT), the latency before the first output token is generated.

\subsection{KV-Cache Reuse in RAG Systems}
To reduce TTFT in RAG systems, \emph{stitched-cache reuse} approaches~\cite{gim2024promptcache,lu2024turborag} are implemented to process each knowledge-base chunk in isolation and store its KV cache offline for future requests.

At request time, the system stitches together the KV caches of the retrieved chunks for decoding instead of prefilling these chunks from scratch. However, isolated prefill omits cross-chunk interactions, preventing the model from connecting related evidence across chunks and degrading generation quality.

\begin{figure}[t]

    \centering

    \includegraphics[width=\columnwidth]{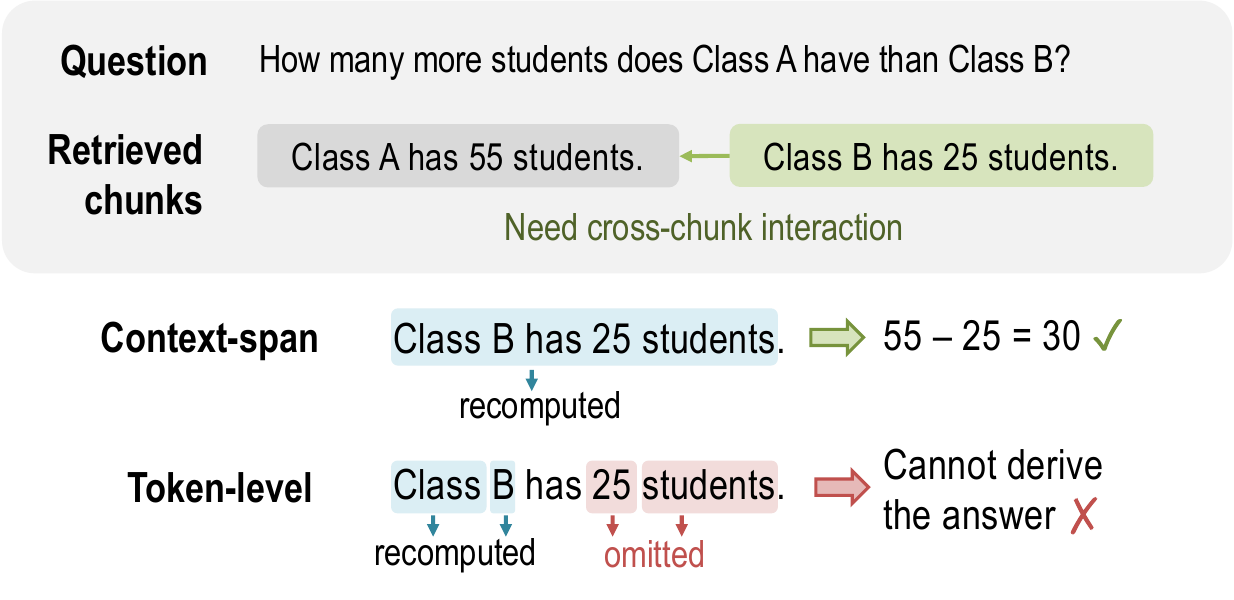}

    \caption{An example of semantic fragmentation in token-level selective recomputation. Recomputing scattered token positions can fragment a coherent semantic span and leave task-relevant cross-chunk interaction incompletely repaired.}

    \label{fig:seg}

\end{figure}



A straightforward approach is to sparsely repair the missing cross-chunk interactions within a tolerable latency budget. 
\textit{Selective recomputation} uses runtime signals to select a subset of token positions for recomputation while reusing the cached KV states at the remaining positions.
For instances, CacheBlend~\cite{yao2025cacheblend} selects the top-$k$ positions based on the divergence between reused and freshly recomputed $V$ vectors after an early-layer forward pass, while InfoFlow KV~\cite{teng2025infoflow} uses attention weights as the selection signal. ProphetKV~\cite{wang2026prophetkv} further conditions token selection
on the user query to prioritize query-relevant positions. Despite using different selection signals, these methods formulate cache repair as \textit{token-level selective recomputation}. By recomputing only selected positions, they partially repair cross-chunk interactions while reducing prefill latency relative to full-prompt prefill.

\subsection{Limits of Token-Level Selective Recomputation}
Effective selective recomputation should meet two requirements. First, the selected recomputation targets should capture content relevant to the current task; prior work shows that token-level selection can miss such query-relevant content~\cite{wang2026prophetkv}. Second, repair should determine which cross-chunk interactions are worth repairing. This decision is inherently pairwise, whereas token-level selection is unary: recomputing a selected token repairs its interactions with the entire causal prefix, including interactions that may be irrelevant to the current task. Prevailing token-level methods do not jointly address task relevance and pairwise cross-chunk repair (i.e., interaction-selection gap). Beyond this gap, we observe two additional limitations of token-level selective recomputation.

\subsubsection{Semantic Fragmentation}
\label{sec:fragment}

Retrieved chunks are typically formed by segmenting documents in the knowledge base into contiguous passages and often exhibit semantic coherence. Task-relevant information is therefore frequently expressed through context spans across multiple tokens rather than isolated token positions. 

However, existing token-level selective recomputation methods select isolated token positions without explicitly preserving the surrounding semantic context. Figure~\ref{fig:seg} illustrates this problem in a QA example that requires a cross-chunk interaction. 
Token-level recomputation selects scattered positions but omits ``25 students'', resulting in an incomplete repair of the relevant context and preventing the model from deriving the answer. We refer to this failure as \textbf{semantic fragmentation}.

\begin{figure}
    \centering
    \includegraphics[width=0.8\linewidth]{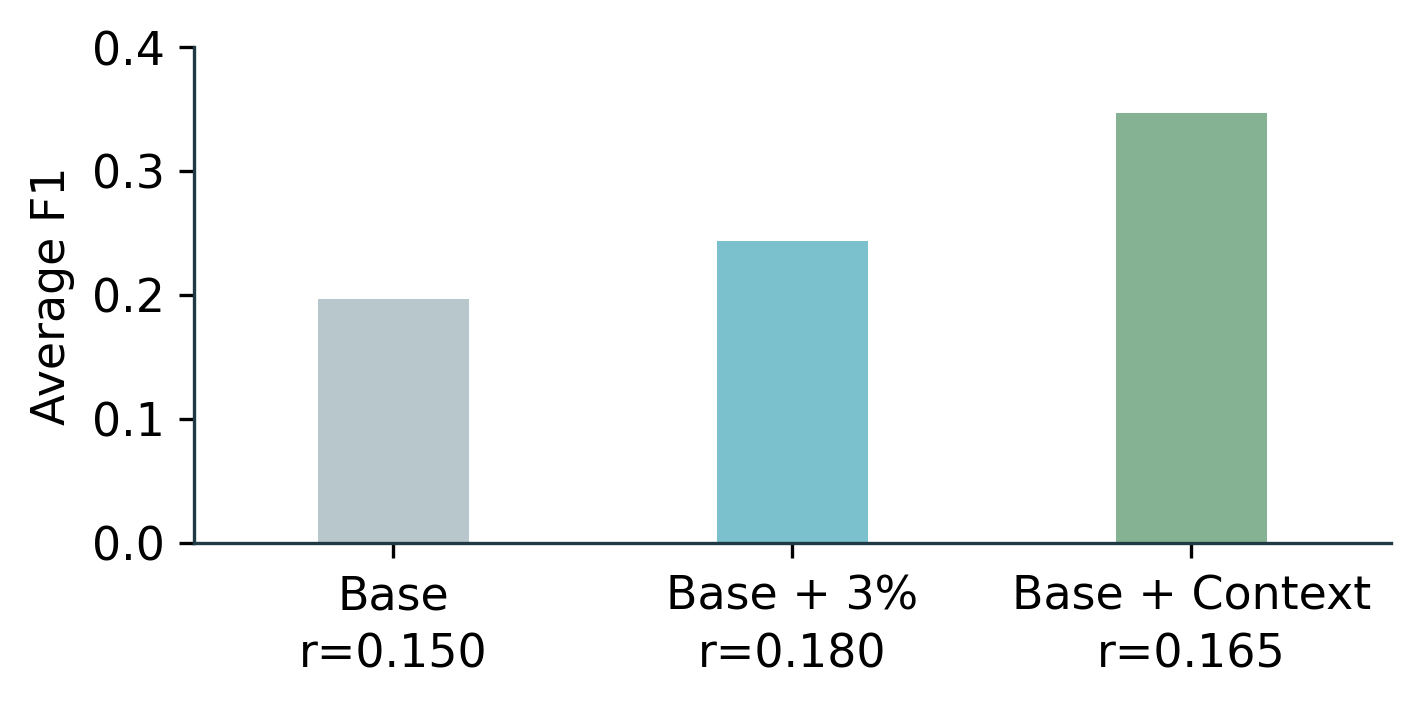}
    \caption{Context span repair mitigates semantic fragmentation and improves F1.}
    \label{fig:semantic_fragmentation}
\end{figure}

To quantify semantic fragmentation, we analyze 300 HotpotQA questions using CacheBlend~\cite{yao2025cacheblend} with its default recomputation ratio of 0.15, denoted as \emph{Base}. HotpotQA provides sentence-level supporting-fact annotations, allowing us to identify task-relevant context directly. 
For each question, we take the annotated supporting sentence that appears latest in the input sequence, since it can attend to the preceding supporting evidence under causal attention. We define the three-sentence span centered on this sentence as the \emph{supporting context}.

In 63 questions (21.0\%), \emph{Base} selects more than 20\% of the supporting context tokens for recomputation but still produces an incorrect answer. For these cases, we additionally recompute the entire supporting context, denoted as \emph{Base + Context}. As a control, we rerun the original token-level selection with a comparable recomputation ratio (\emph{Base + 3\%}). Figure~\ref{fig:semantic_fragmentation} shows that \emph{Base + Context} improves F1 from 19.7 to 34.7, whereas \emph{Base + 3\%} improves F1 only to 24.3. 
These results show that effective repair depends not only on how much is recomputed, but also on preserving semantically coherent context, motivating a repair granularity aligned with such context.

\begin{figure}[t]

    \centering

    \includegraphics[width=\columnwidth]{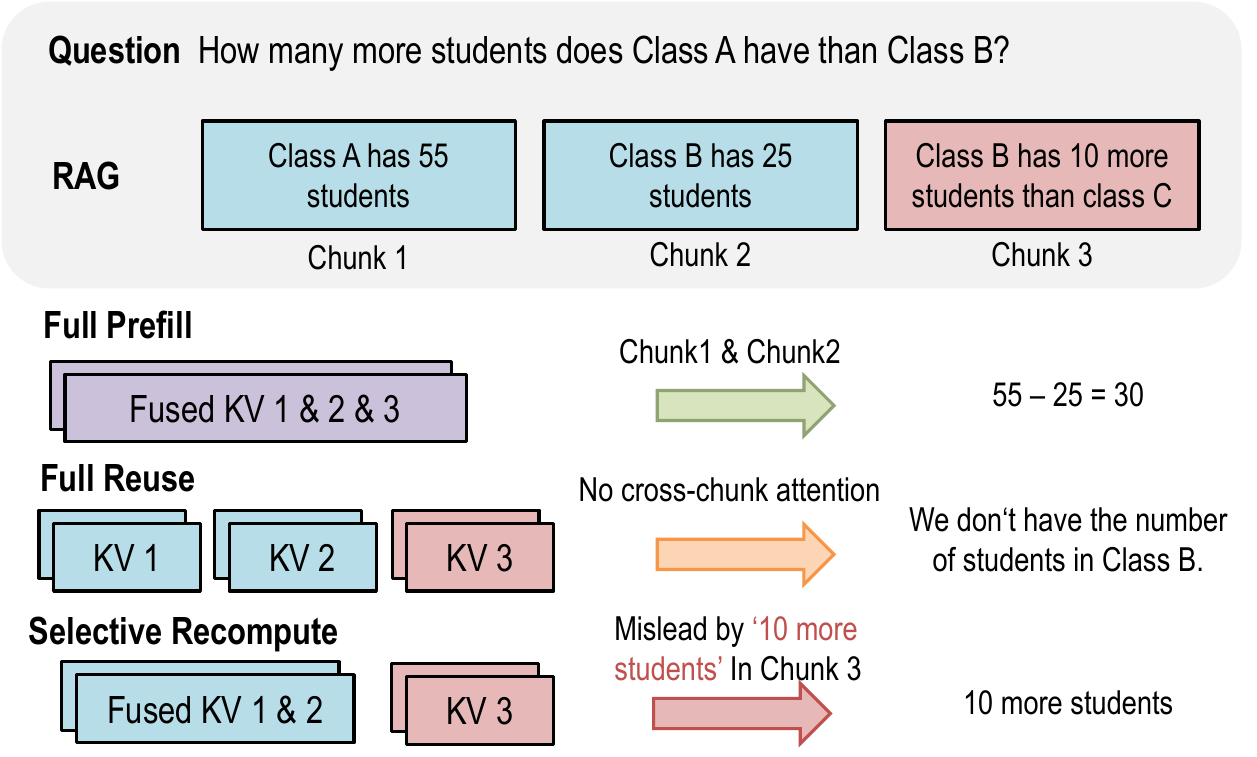}

    \caption{An example of distractor leakage. Selective recomputation restores the task-relevant cross-chunk interaction, but content without recomputation still steers generation toward an incorrect answer.}

    \label{fig:distractor}

\end{figure}

\begin{figure}
    \centering
    \includegraphics[width=\linewidth]{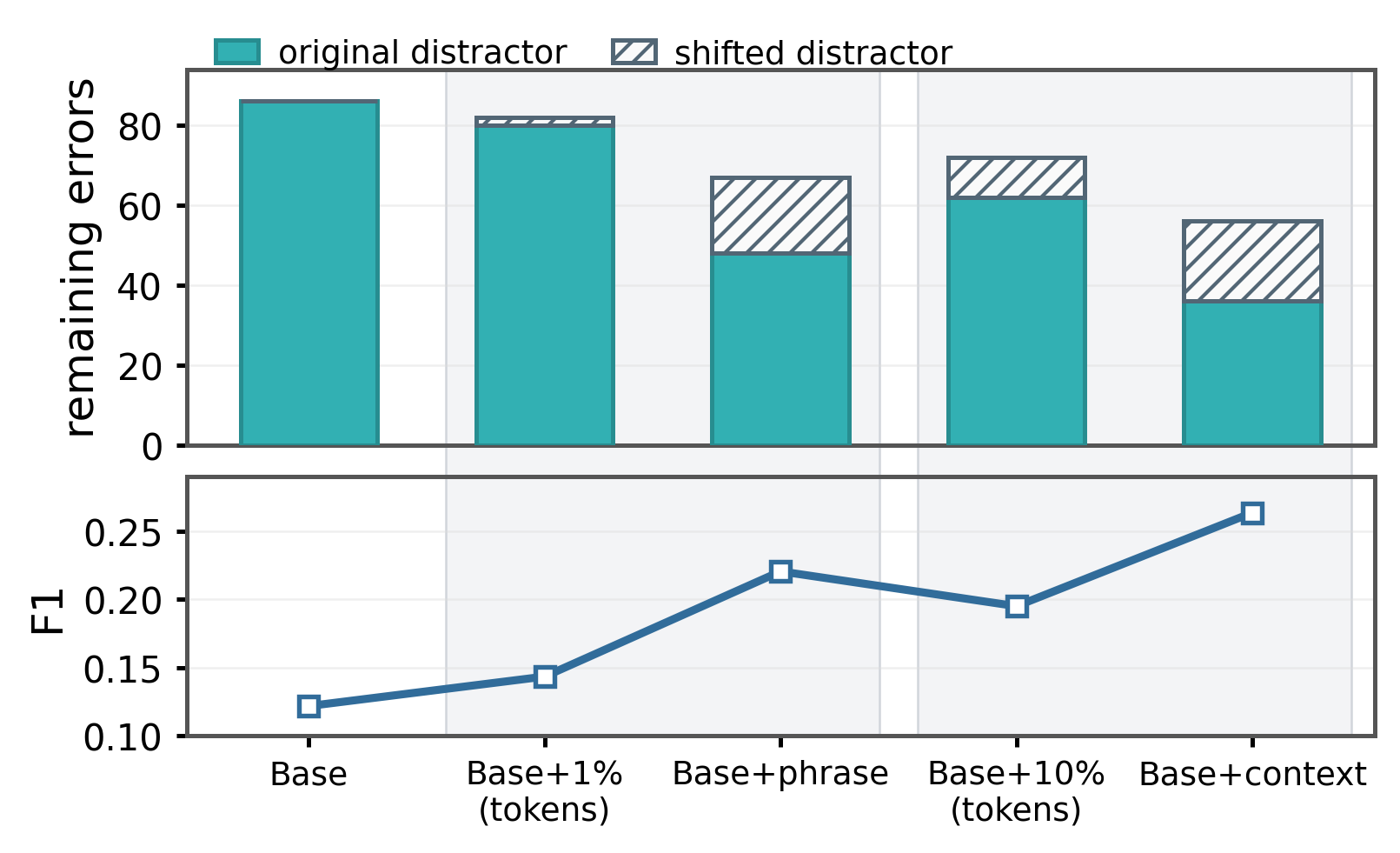}
    \caption{Targeted recomputation reduces distractor-derived incorrect output and improves F1. Bars show the remaining incorrect outputs among 86 HotpotQA cases. Hatched regions indicate outputs that shift to another distractor after recomputation. The line shows F1, and gray bands mark matched-budget comparisons.}
    \label{fig:motivation_distractor}
\end{figure}


\subsubsection{Distractor Leakage}
\label{sec: distractor}
Prior work has shown that irrelevant context can distract language models~\cite{shiLLmdistracted}. We observe a related issue in token-level selective recomputation: positions not selected for recomputation can still affect inference. These positions continue to reuse KV cache from isolated prefill and may steer the model toward irrelevant content. Figure~\ref{fig:distractor} illustrates this problem. The retrieved chunks contain two facts sufficient to answer the question: ``Class A has 55 students'' and ``Class B has 25 students''. Full-prompt prefill captures the required cross-chunk interaction and correctly answers ``Class A has 30 more students''. Stitched-cache reuse misses this interaction and fails to derive the correct answer. Selective recomputation successfully repairs the interaction between the two supporting facts, yet the model still produces the incorrect answer ``10 more students.'' This answer exactly matches content in chunk~3, whose tokens are not selected for recomputation. We refer to such answer-affecting content outside the recomputed positions as a \emph{distractor}, and its residual influence on generation as \textbf{distractor leakage}.



To quantify this problem, we analyze the same 300 HotpotQA questions under the \emph{Base} configuration defined in \S\ref{sec:fragment}. In 86 cases (28.7\%), the incorrect answer matches a phrase outside the recomputed positions; we treat this matched phrase as the \emph{distractor}. To test whether its residual influence stems from reuse without recomputation, we first recompute the distractor phrase, denoted \emph{Base + Phrase}, and further expand recomputation to its surrounding three-sentence context (\emph{Base + Context}), following the context definition in \S\ref{sec:fragment}. As controls, we evaluate the original token-level selection at the recomputation ratios of \emph{Base + Phrase} and \emph{Base + Context}, respectively. This comparison isolates the effect of recomputing distractor-related content from that of simply increasing the recomputation ratio under token-level selection.


Figure~\ref{fig:motivation_distractor} shows that recomputing the identified distractors substantially reduces their residual influence. \emph{Base + Phrase} reduces the number of requests reproducing the distractor-derived answer of \emph{Base} from 86 to 48, a 44.2\% reduction. \emph{Base + Context} further reduces it to 36, a 58.1\% reduction. 
In contrast, the ratio-adjusted \emph{Base} controls retain 80 and 62 such answers, respectively. Both \emph{Base + Phrase} and \emph{Base + Context} also achieve substantially higher F1 than their ratio-matched controls. 
These results indicate that the residual influence of distractor content reused without recomputation contributes substantially to the incorrect answers.

However, targeted recomputation is not a practical solution to distractor leakage. The hatched regions in Figure~\ref{fig:motivation_distractor} show that some requests shift to answers associated with a different distractor after the original one is recomputed. Moreover, identifying which non-recomputed content will become a distractor during inference is difficult. Effective mitigation therefore calls for a lightweight mechanism that limits the residual influence of non-recomputed content without explicitly locating distractors or expanding recomputation.


\subsubsection{Design Challenges}
Together, the need to explicitly identify query-relevant cross-chunk interactions and the two limitations above lead to three design challenges for effective cache repair:
\textbf{(1) Repair granularity:} how to preserve coherent semantic context during repair?
\textbf{(2) Interaction selection:} how to identify cross-chunk interactions worth repairing for the current query?
\textbf{(3) Leakage mitigation:} how to limit the residual influence of distractors without excessive recomputation?

Because cache reuse is ultimately intended to reduce prefill latency, addressing these challenges must also preserve its efficiency advantage, making low-overhead execution a system-level requirement.

\captionsetup[subfigure]{font=small, skip=2pt}
\captionsetup[figure]{skip=4pt}

\begin{figure*}[t]
    \centering
    \begin{subfigure}[t]{0.43\textwidth}
        \centering
        \includegraphics[width=0.9\linewidth]{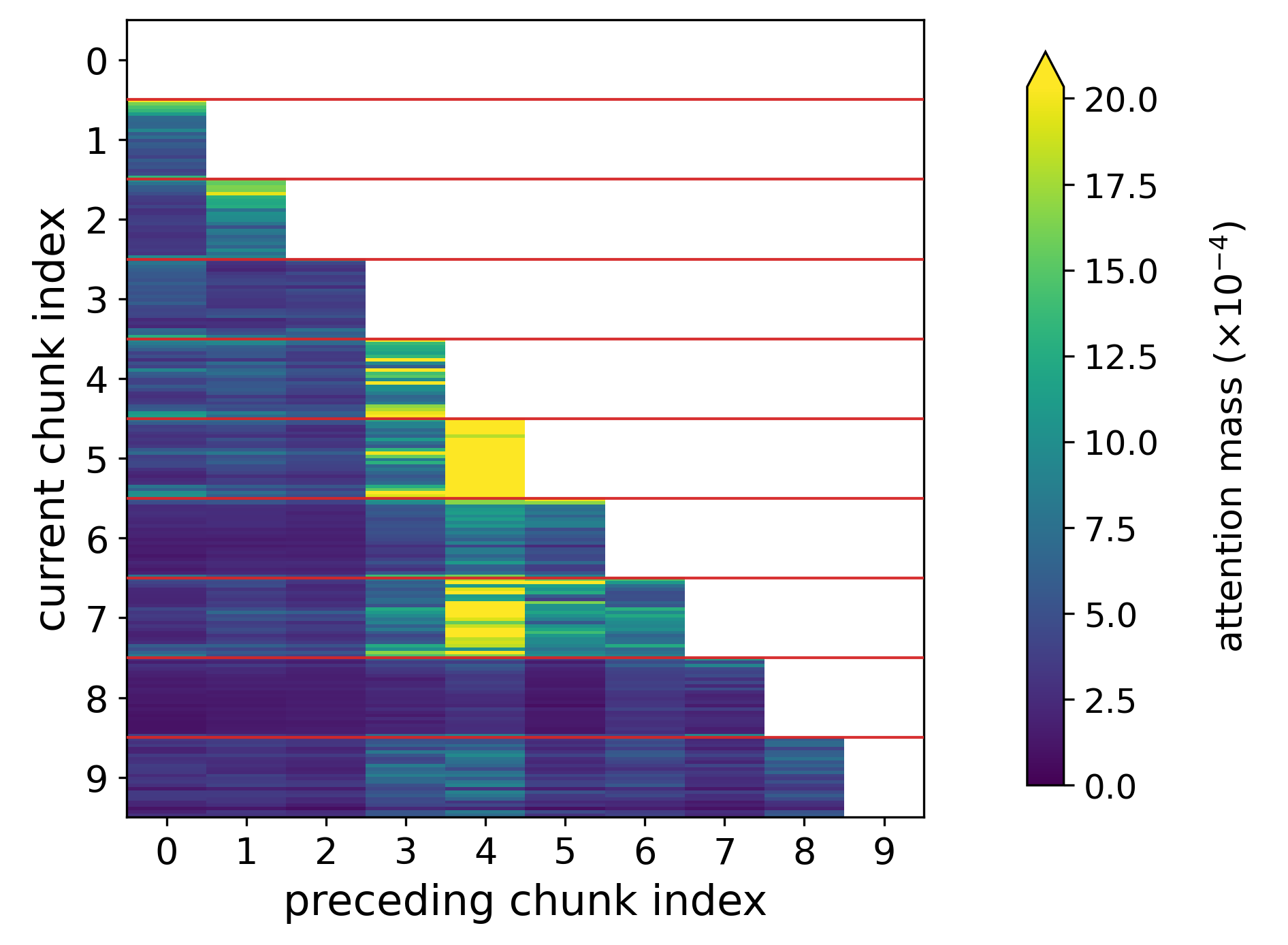}
        \caption{Token-to-chunk normalized mass.}
        \label{fig:insight1-a}
    \end{subfigure}
    \hspace{0.02\textwidth}
    \begin{subfigure}[t]{0.43\textwidth}
        \centering
        \includegraphics[width=0.9\linewidth]{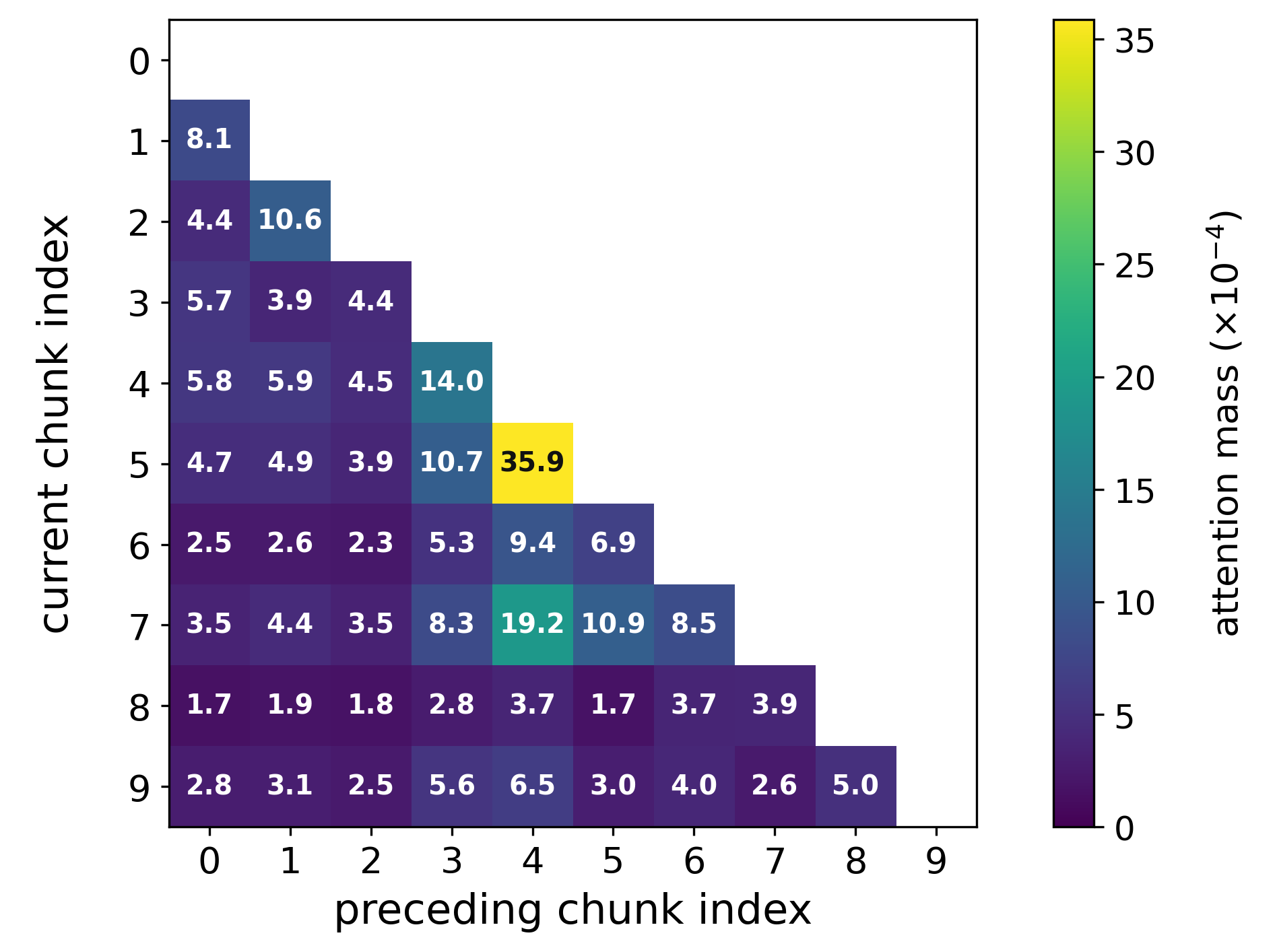}
        \caption{Chunk-to-chunk normalized mass.}
        \label{fig:insight1-b}
    \end{subfigure}
    \caption{Attention-mass patterns under full-prompt prefill
    for the top-10 retrieved chunks of Mistral-7B on HotpotQA.
    Red lines mark chunk boundaries. Tokens within a chunk exhibit similar attention profiles over preceding chunks, while interaction strength varies across chunk pairs.}
    \label{fig:insight1}
\end{figure*}
\section{Insights of Cross-Chunk Cache Repair}
\label{sec:insight}


This section presents three empirical analyses that address the design challenges: cross-chunk attention patterns for repair granularity, semantic relations for interaction selection, and isolated-prefill bias for lightweight distractor mitigation.

\subsection{Attention Metrics}
\label{sec:insight-notation}

To characterize how attention changes between full-prompt prefill and isolated prefill, we define \emph{attention mass}, which aggregates token-level attention weights over a specified token region. 

\paragraph{Setup.}
Let $\alpha_{ij}$ denote the post-softmax attention weight from query token $i$ to key token $j$ after causal masking, with $\sum_{j\le i}\alpha_{ij}=1$. Unless otherwise stated, we report last-layer attention averaged across heads.

\paragraph{Attention mass.}
Let $A$ and $B$ denote token spans on the query and key sides, respectively. For a query token $i \in A$, we define its attention mass assigned to $B$ as
$M_{i,B}=\sum_{j\in B}\alpha_{ij}$. The attention mass from $A$ to $B$ is
\begin{equation}
M_{A,B}
=
\sum_{i\in A}\sum_{j\in B}\alpha_{ij}.
\end{equation}

Because raw mass increases with span size, we also define length-normalized variants:
\begin{equation}
\widetilde{M}_{i,B}
=
\frac{M_{i,B}}{|B|},
\qquad
\widetilde{M}_{A,B}
=
\frac{M_{A,B}}{|A||B|}.
\end{equation}

\paragraph{Self-mass ratio.}
For a token span $A$, we define its \emph{self mass} as $M_{A,\mathrm{self}}=M_{A,A}$ and compare full-prompt and isolated prefill using the ratio
$R_A=M_{A,\mathrm{self}}^{\mathrm{full}}/M_{A,\mathrm{self}}^{\mathrm{iso}}$.

\subsection{Chunk Pairs Form a Natural Repair Unit}
\label{sec:insight-chunk-pair}

\paragraph{Insight~1.}
Chunk pairs provide a natural repair granularity by preserving coherent context within each chunk while retaining the pair-specific structure of cross-chunk interactions.

We instantiate the attention-mass metrics at the chunk level. 
Let $C_1, \ldots, C_N$ denote the retrieved chunks. For a token $i \in C_a$ and a preceding chunk $C_b$ with $b<a$, we write
$\widetilde{M}_{i,b}:=\widetilde{M}_{i,C_b}$ and
$\widetilde{M}_{a,b}:=\widetilde{M}_{C_a,C_b}$,
denoting token-to-chunk and chunk-to-chunk normalized attention mass, respectively.

\paragraph{Within-chunk consistency.}
Figure~\ref{fig:insight1}(a) shows the token-to-chunk normalized attention mass $\widetilde{M}_{i,b}$. Tokens within the same chunk exhibit similar attention distributions over preceding chunks. For example, most tokens in Chunks~5 and~7 assign substantially more mass to Chunk~4 than to their other predecessors.
This consistency persists across $200$ HotpotQA questions, where the average cosine similarity between each token's attention-mass profile and its chunk mean exceeds $0.95$ for nearly all chunks. Appendix~\ref{sec:appendix-granularity} reports the full distributions. This consistency supports representing cross-chunk interactions at the chunk level rather than at individual token positions.

\paragraph{Pair-specific cross-chunk structure.}
Figure~\ref{fig:insight1}(b) aggregates the same attention mass at the chunk-pair level. The preference of Chunks~5 and~7 for Chunk~4 remains visible after aggregation, while interaction strength varies across preceding chunks. We observe the same pairwise variation across 200 HotpotQA questions (Appendix~\ref{sec:appendix-granularity}).
However, token-level repair does not explicitly represent this pair-specific structure: once a token is selected, its interactions with the entire causal prefix are restored together. By contrast, chunk-pair repair provides a granularity aligned with this pair-specific cross-chunk structure.

These observations establish chunk pairs as a natural repair granularity: chunks provide coherent units for aggregating token-level interactions, while pairwise organization keeps interactions with different preceding chunks distinct.

\subsection{Shared Entities Indicate Cross-Chunk Relations}
\label{sec:insight-signal-space}


\begin{figure}[t]
    \centering
    \begin{subfigure}[t]{0.49\linewidth}
        \centering
        \includegraphics[width=\linewidth]{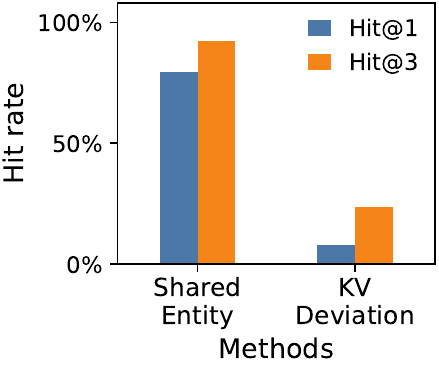}
        \caption{Query-to-chunk relation.}
        \label{fig:shared_entity_hit}
    \end{subfigure}\hfill
    \begin{subfigure}[t]{0.49\linewidth}
        \centering
        \includegraphics[width=\linewidth]{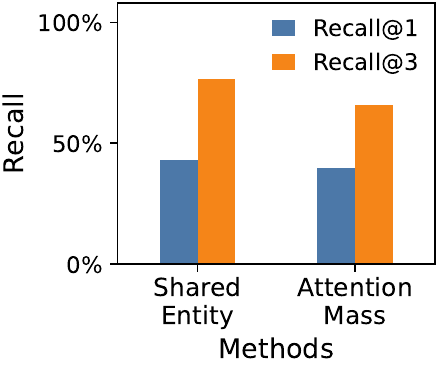}
        \caption{Chunk-to-chunk relation.}
        \label{fig:shared_entity_recall}
    \end{subfigure}
    \caption{Entity overlap provides a lightweight signal for identifying task-relevant chunks and their cross-chunk relations on 200 HotpotQA questions.}
    \label{fig:shared_entity_vs_internal_signals}
\end{figure}

\paragraph{Insight~2.}
Shared entities provide a lightweight signal for question-relevant pair selection. Question entities help identify task-relevant chunks, while shared entities link them to related repair partners.

Insight~1 establishes chunk pairs as a natural repair unit, but does not determine which pairs are relevant to the current question. We therefore examine whether entity overlap can provide a lightweight semantic signal for pair selection.

We evaluate entity overlap in two settings. First, we rank retrieved chunks by their entity overlap with the question and measure whether at least one annotated supporting chunk appears in the top-$k$. Compared with KV deviation, a model-internal signal for selecting recomputation positions, entity overlap achieves 79.5\% Hit@1 and 92.5\% Hit@3 across 200 HotpotQA questions (Figure~\ref{fig:shared_entity_hit}). Second, given one annotated supporting chunk, we rank remaining chunks by their entity overlap with it and measure whether the other supporting chunk appears in the top-$k$. Entity overlap reaches 43.3\% Recall@1 and 76.8\% Recall@3, substantially outperforming cross-chunk attention mass (Figure~\ref{fig:shared_entity_recall}). These results show that entity overlap captures both question relevance and semantic relations across task-relevant chunks.

\begin{figure}
    \centering
    \includegraphics[width=0.9\linewidth]{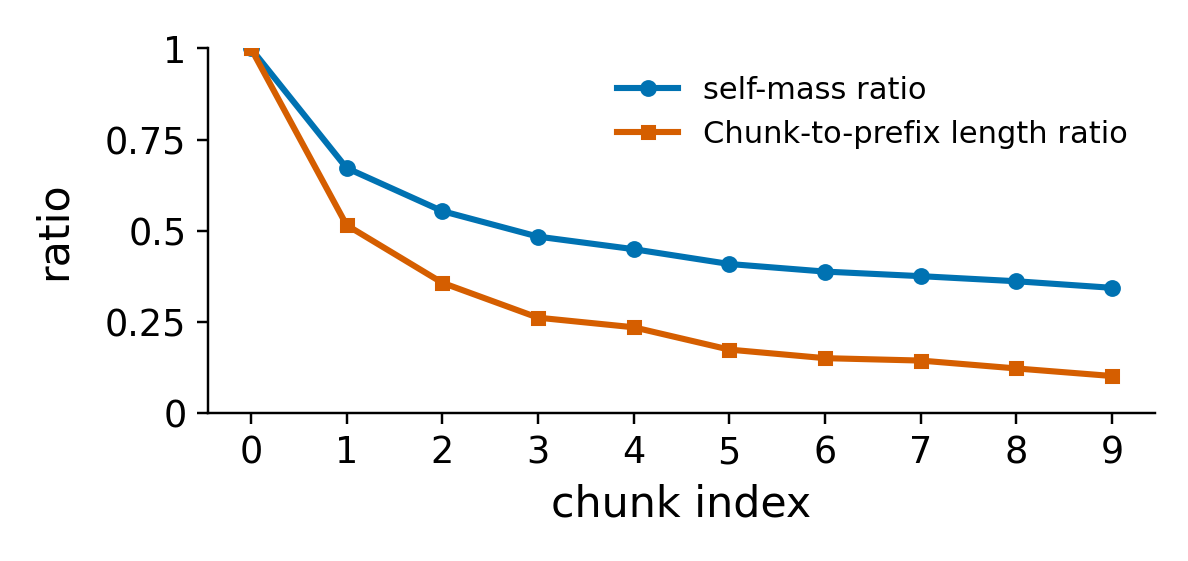}
    \caption{The self-mass ratio decreases with chunk position, and the chunk-to-prefix length ratio follows the same position-dependent trend.}
    \label{fig:position_mass}
\end{figure}

\subsection{Isolated-Prefill Bias Is Position-Dependent}
\label{sec:insight-scaling}

\paragraph{Insight~3.}
The chunk-to-prefix length ratio provides a lightweight structural signal for the position-dependent mismatch in within-chunk attention between isolated and full-prompt prefill.

Under isolated prefill, attention at each position is normalized only over its chunk-local causal context, whereas full-prompt prefill additionally includes preceding chunks. As the prefix grows, full-prompt prefill can allocate more attention mass to preceding chunks, leaving less within the current chunk. Since post-softmax attention weights directly scale value vectors, isolated prefill assigns greater aggregate weight to the value vectors at positions within the current chunk.
When this KV cache is reused without recomputation, irrelevant content within the chunk can retain disproportionate influence and act as the distractors observed in \S\ref{sec: distractor}.

To quantify this effect, for each retrieved chunk $C_a$, we compute its Layer-0 self-mass ratio $R_a := R_{C_a}$. We use Layer~0 to isolate the effect of the missing prefix before deeper layers further mix contextual information. $R_a$ captures how the aggregate attention weight assigned within the current chunk changes between full-prompt and isolated prefill.

Figure~\ref{fig:position_mass} shows that $R_a$ decreases as the causal prefix grows, with a sharp drop for early chunks followed by a more gradual decline. To capture this trend, we use the \emph{chunk-to-prefix length ratio}, $\rho_a = |C_a|/\sum_{b\leq a}|C_b|$, which measures the current chunk's relative size within its causal context. As shown by the orange curve, $\rho_a$ exhibits a similar position-dependent shape. Since it depends only on chunk lengths, $\rho_a$ provides a lightweight signal for mitigating the bias introduced by isolated prefill.

\section{System Design}
\label{sec:design}
\begin{figure*}[t]
    \centering
    \includegraphics[width=0.95\textwidth]{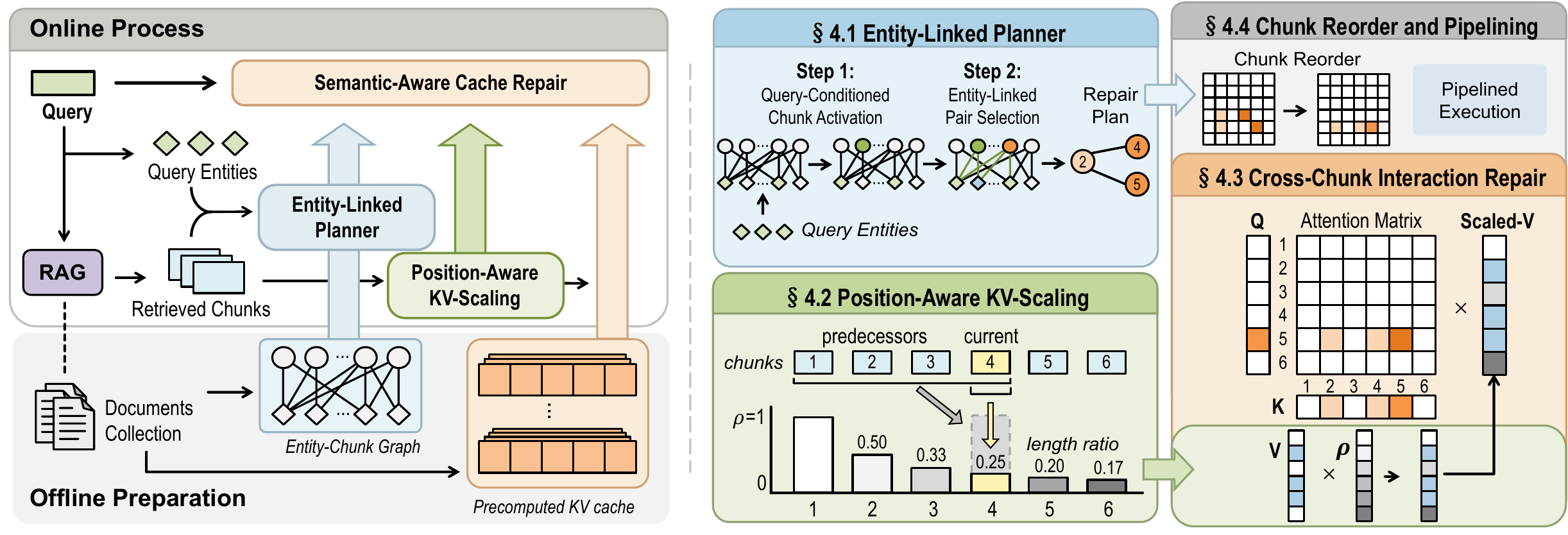}
    \caption{CARVE Overview.}
    \label{fig:carve}
\end{figure*}

Building on the observations in Section~\ref{sec:insight}, we present CARVE, a RAG KV-cache reuse system for Query-conditioned cross-chunk repair. As shown in Fig.~\ref{fig:carve}, CARVE combines an \emph{Entity-Linked Planner} to identify repair targets, \emph{Position-Aware KV Scaling} to mitigate distractor leakage, \emph{Runtime Optimizations} for efficient execution, and \emph{Cross-Chunk Interaction Repair} for chunk-pair repair.
The workflow is divided into offline preparation and online processing.

\paragraph{Offline preparation}
CARVE prefills each chunk in isolation and stores its KV cache, following the standard workflow of RAG KV-reuse methods~\cite{yao2025cacheblend,lu2024turborag}. It also constructs an entity--chunk graph over the knowledge base, linking chunks through their shared entities. Both the KV caches and the entity-chunk graph are constructed before any requests arrive and updated as the knowledge base changes.

\paragraph{Online processing}
When a request arrives, CARVE takes the user query and its retrieved chunks as input. The \emph{Entity-Linked Planner}(Section~\ref{sec:planner}) combines query entities extracted from the user query with the offline entity--chunk graph to generate a repair plan over task-relevant chunk pairs.
In parallel, \emph{Position-Aware KV Scaling} (Section~\ref{sec:vscaling}) derives position-dependent scaling factors and applies them to reused value vectors. CARVE then applies chunk reordering and pipelining to reduce repair overhead, while \emph{Cross-Chunk Interaction Repair} uses the repair plan and scaled value vectors to restore the selected cross-chunk interactions during prefill. The resulting KV cache is used for subsequent decoding.

\subsection{Entity-Linked Planner}
\label{sec:planner}
For each request, the Entity-Linked Planner identifies chunk pairs whose cross-chunk interactions should be repaired during prefill. It combines query entities and retrieval relevance with an entity--chunk graph constructed offline, without relying on runtime model-internal signals for pair selection.

\label{sec:planner-graph}

\paragraph{Entity-Chunk Graph.}
To capture entity-level semantics, CARVE constructs an \textit{entity--chunk graph} offline over the knowledge base. Entities are extracted from chunks and deduplicated across the knowledge base, forming a bipartite graph of chunk and entity nodes, where an edge indicates that an entity appears in a chunk. The resulting graph provides the entity-level structure for query-conditioned planning at request time.

\paragraph{Query-conditioned planning.}
\label{sec:planner-twostep}
At request time, the planner generates a budget-constrained repair plan that targets cross-chunk interactions relevant to the current query. It first selects an \emph{activation set} of retrieved chunks aligned with the query, and then uses entity links from each activated chunk to score candidate chunk pairs and select a repair plan under a global budget.

\paragraph{Step 1: Query-conditioned Chunk Activation.}
The planner first selects a small set of retrieved chunks that are relevant to the query, which serve as the activation set for subsequent linked expansion. 
At request time, the planner extracts the query entity set \(E(q)\)  and measures query-entity coverage for each retrieved chunk.
Let $\mathcal{C}_{\text{ret}}$ denote the chunks returned by the retriever. 
For each $c \in \mathcal{C}{\mathrm{ret}}$, the planner computes $\operatorname{sim}_E(q,c)$, where $\operatorname{sim}_E(x,y)$ denotes the
inverse document frequency (IDF)-weighted cosine similarity between the entity sets of $x$ and $y$. The planner then combines this similarity with normalized retrieval relevance:
\begin{equation}
A(c)=\lambda\,\operatorname{sim}_E(q,c)+(1-\lambda)R(c).
\end{equation}
where $\lambda$ controls their relative contribution. The top $k_{\mathrm{act}}$ chunks under $A(c)$ form the activation set $\mathcal{C}_{\mathrm{act}}$.

\paragraph{Step 2: Entity-Linked Pair Selection.}
For each activated chunk $c_a \in \mathcal{C}_{\mathrm{act}}$, the planner
independently constructs an entity activation profile and uses it to score
candidate chunk pairs. assigns each entity \(e\) a base score: \(D_{c_a}(e)=\mathrm{IDF}(e)\) if \(e\in E(c_a)\), and \(0\) otherwise.
The planner then scores entities outside \(c_a\) at the chunk level. For each retrieved chunk \(c_u \neq c_a\), all entities in \(E(c_u)\) receive a common link score determined by the chunk's relevance to both \(c_a\) and the query:
\begin{equation}
L(c_a,c_u)
=
\operatorname{sim}_E(c_a,c_u)\,
\operatorname{sim}_E(q,c_u).
\label{eq:entity-link-score}
\end{equation}
This score is high only when \(c_u\) is related both to the activated chunk and to the query. The final activation score of each entity is the maximum of its base score and the link scores assigned through all chunks containing that entity. We denote this final activation score by \(H_{c_a}(e)\).

For each candidate chunk $c_c$, the planner aggregates the activation scores of its entities to quantify its entity-level link to $c_a$. It then incorporates the candidate's normalized retrieval relevance to obtain the final pair score:
\begin{equation}
\begin{aligned}
B(c_a,c_c)
&= \frac{1}{|E(c_c)|}\sum_{e\in E(c_c)} H_{c_a}(e),\\
S(c_a,c_c)
&= B(c_a,c_c)R(c_c).
\end{aligned}
\label{eq:pair-score}
\end{equation}
The planner computes these scores independently for each activated chunk and
selects the globally highest-scoring pairs under a repair budget $b$ to form
the repair plan.

\subsection{Position-Aware KV-Scaling}
\label{sec:vscaling}
Content reused without recomputation retains the KV cache produced by isolated prefill and can contribute to distractor leakage.
As discussed in Section~\ref{sec:insight-scaling}, the mismatch in within-chunk value weighting between isolated and full-prompt prefill follows a position-dependent pattern. \emph{Position-Aware KV Scaling} uses the chunk-to-prefix length ratio to scale reused value vectors and mitigate this residual influence.

\paragraph{Chunk-level Scaling}
\label{sec:vscaling-alpha}
CARVE uses the chunk-to-prefix length ratio \(\rho_i\) defined in Section~\ref{sec:insight-scaling} as the base scaling factor for chunk \(C_i\). 
CARVE leaves both endpoints of each selected repair pair unscaled and applies \emph{Position-Aware KV Scaling} only to the remaining reused chunks.
For each position \(j\in C_i\) in a scaled chunk, CARVE scales its value vector as \(v_j'=\rho_i v_j\). Because \(\rho_i\) depends only on chunk lengths, this scaling introduces negligible computation overhead.

CARVE scales only \(V\) while leaving \(K\) unchanged, since scaling \(K\) would alter the attention logits and hence the attention distribution, whereas scaling \(V\) directly adjusts the contribution of reused content after attention weights are determined.

\paragraph{Confidence-aware relaxation.}
Position-aware scaling can suppress useful information when the repair plan misses task-relevant interactions. CARVE therefore modulates the base scaling factor using the confidence of the chunk activation decision. When the activated chunk is clearly separated from the remaining chunks, CARVE retains $s_i^{\mathrm{PA}}$; when confidence is low, it moves the applied factor toward $1$, reducing the attenuation of reused content. Appendix~\ref{sec:confidence-relaxation} gives the exact modulation function.

\subsection{Cross-Chunk Interaction Repair}
\label{sec:recompute}
\emph{Cross-Chunk Interaction Repair} combines the repair plan produced by the \emph{Entity-Linked Planner} with the scaled value vectors from \emph{Position-Aware KV Scaling}. During prefill, CARVE executes the chunk-pair repair plan while reusing the cached KV states of the remaining chunks. 
For any chunk order in the prompt, each selected chunk pair induces a causal source-target relation, with the preceding chunk serving as the source and the later chunk as the repair target. Selected pairs that share the same target are merged into a visibility set $\mathcal{V}_i$. For each repair target \(C_i\), CARVE recomputes the entire chunk.
Each position in \(C_i\) attends causally to preceding positions within \(C_i\), as well as to the KV states of the selected source chunks in \(\mathcal{V}_i\). This preserves the target's intra-chunk attention while restoring the planned cross-chunk interactions at the chunk-pair granularity identified in Section~\ref{sec:insight-chunk-pair}.

CARVE uses the scaled $V$ vectors from Section~\ref{sec:vscaling} for the remaining reused chunks, while both endpoints of selected repair pairs remain unscaled. The user query is processed in the same prefill pass and attends to the KV states of all retrieved chunks, including both repaired and reused states. The resulting KV cache is then used for decoding.

\subsection{Chunk Reordering and Pipelining}
The repair execution described above leaves two opportunities to reduce TTFT: reducing the number of chunks that require downstream recomputation, and overlapping request preparation with GPU execution.

\begin{figure}
    \centering
    \scalebox{1}{%
        \includegraphics[width=0.95\linewidth]{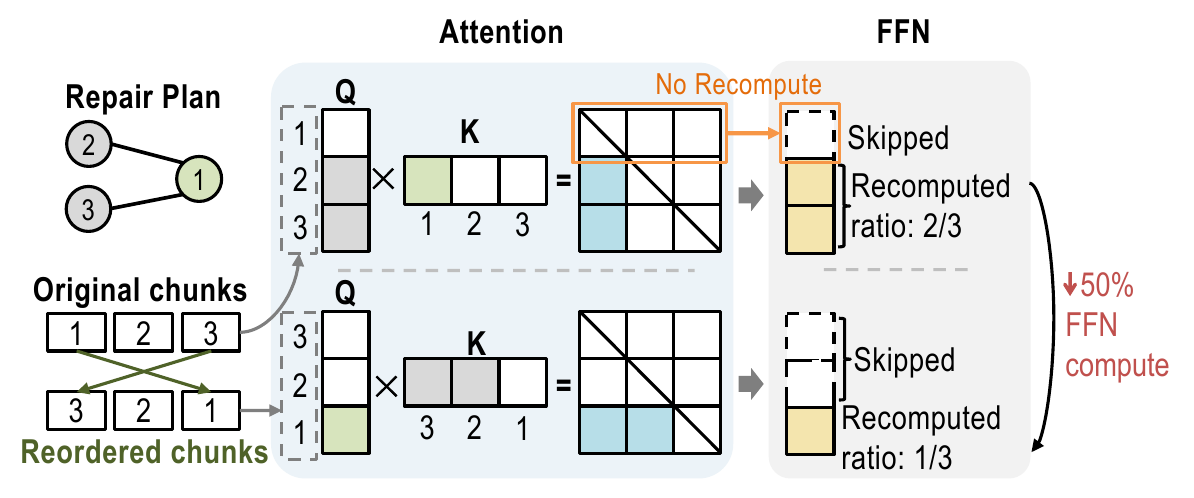}%
    }
    \caption{Chunk reordering reduces FFN recomputation. The figure shows only repaired cross-chunk interactions. Intra-chunk causal attention is omitted for clarity in the figure.}
    \label{fig:reorder}
\end{figure}

\paragraph{Reducing FFN Recomputation via Chunk Reordering.}
The FFN cost of a repair plan depends on the input order of the chunks involved in its repair edges. For each repaired cross-chunk interaction, the preceding source chunk provides cached \(K/V\) states, while the later target chunk provides recomputed \(Q\) vectors. The resulting target hidden states must then pass through the FFN.
Figure~\ref{fig:reorder} illustrates this effect for edges $(1,2)$ and $(1,3)$. Under the original order $(1,2,3)$, Chunks~2 and~3 become repair targets and therefore require FFN recomputation. Because the repair plan does not prescribe a fixed chunk order, CARVE can reorder chunks to reduce the number of repair targets. After reordering the chunks as $(3,2,1)$, Chunk~1 becomes the shared target of both edges, so only Chunk~1 requires downstream FFN recomputation. For equal-length chunks, this reduces the FFN recomputation ratio from \(2/3\) to \(1/3\).

CARVE implements this optimization with a simple reordering rule. For each activated chunk, it identifies its latest repair partner in the input order and, if that partner appears later, swaps the two chunks. This places the activated chunk after its repair partners, allowing multiple repair edges to share it as the target and thereby reducing downstream FFN recomputation.

\begin{figure}
    \centering
    \scalebox{1}[0.85]{%
        \includegraphics[width=0.95\linewidth]{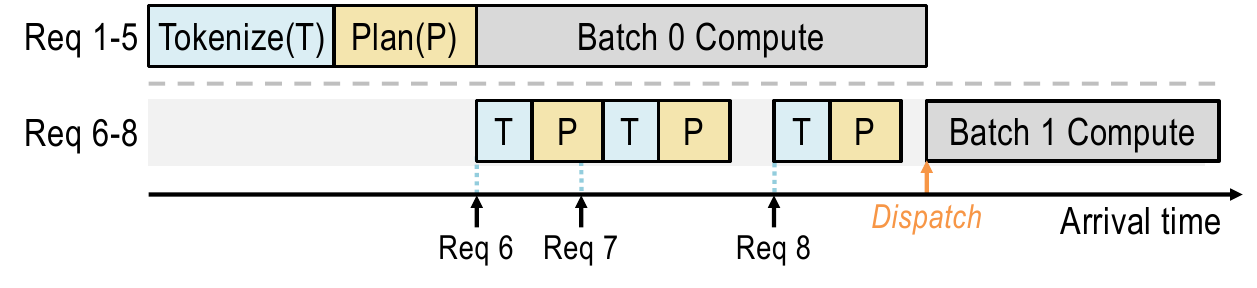}%
    }
    \caption{Preparation--execution pipelining overlaps request preparation with GPU computation.}
    \label{fig:pipeline}
\end{figure}

\paragraph{Layer-Level Load--Compute Pipeline.}
To avoid reserving GPU memory for the full corpus of cached chunks, CARVE stores the KV caches produced by offline isolated prefill in CPU memory and transfers the required cache on demand.
Therefore, KV-cache transfer can become part of the critical path of model execution. CARVE pipelines this transfer at layer granularity: while the GPU computes layer $i$, a separate CUDA copy stream loads the KV cache required by layer $i+1$. This overlap hides much of the CPU-to-GPU transfer latency behind model computation and avoids staging all layers' KV caches on the GPU simultaneously, reducing both transfer stalls and temporary GPU memory usage.

\paragraph{Preparation--Execution Pipeline}
Request preparation can leave the GPU idle between consecutive batches. CARVE overlaps CPU-side preparation, including the dominant costs of tokenization and planning, with GPU execution by asynchronously preparing incoming requests while the current batch is running, as shown in Figure~\ref{fig:pipeline}. When the GPU becomes available, CARVE dispatches up to the maximum batch size from requests whose preparation has completed. This readiness-driven batching reduces inter-batch GPU idle time and improves throughput under sustained load.

\section{Implementation}
\label{sec:impl}

\paragraph{Prototype.}
We implement CARVE in Python on top of vLLM~0.8.5 and PyTorch~2.6 using the
xFormers attention backend. The prototype comprises approximately 5.5K lines
of code, including about 1.4K lines of modifications to vLLM. CARVE extends
vLLM's prefill path with repair-plan execution, position-aware value scaling,
visibility-constrained attention, and selective recomputation, while retaining
its paged KV-cache management and native decode path. We use spaCy~3.8.14 with
\texttt{en\_core\_web\_sm}~3.8.0 for named-entity recognition.

\paragraph{Selective and batched repair prefill.}
CARVE introduces request-scoped execution metadata and threads it through vLLM's serving stack from the request API to the model and attention backend. The metadata records chunk ranges, target-specific visibility sets, gather indices, and value-scaling spans in the final prompt order. 
Before entering the Transformer layers, CARVE gathers the hidden-state spans corresponding to repair targets and the question for online computation.

To support heterogeneous repair plans within a batch, CARVE represents each repair target as a variable-length attention subproblem. At each attention layer, it gathers the reused KV states from the source spans in the target's visibility set and combines them with the target query span. CARVE packs subproblems across targets and requests and uses a block-diagonal causal attention mask to preserve target-specific visibility during batched execution. The question span is processed in the same prefill and attends to all retrieved-chunk KV states, including both repaired and reused ones.

\paragraph{KV loading and scaling.}
Offline-prefilled KV caches are stored per layer in pinned CPU memory and loaded on demand. CARVE uses a dedicated CUDA copy stream and double-buffered staging to pipeline layer-wise KV transfer with GPU computation. Before attention, CARVE applies the precomputed position-aware scaling factors in place to the corresponding reused \(V\) spans.

\paragraph{Positioning and cache write-back.}
CARVE stores offline-prefilled keys before rotary position embeddings (RoPE) are applied, allowing reused chunks to be repositioned after chunk reordering. During prefill, reused and freshly projected keys are rotated using their final absolute prompt positions. Once all keys are aligned to the final prompt layout, CARVE reconstructs the complete request KV sequence by combining the repaired target-chunk KV states, reused KV states of the remaining retrieved chunks, with \(V\)-scaling applied where needed, and the online-computed question KV states. The assembled sequence is then written to vLLM's paged KV cache according to the request's slot mapping. Subsequent decoding proceeds through vLLM's unmodified decode path.

\begin{figure*}[t]
    \centering
    \includegraphics[width=\textwidth]{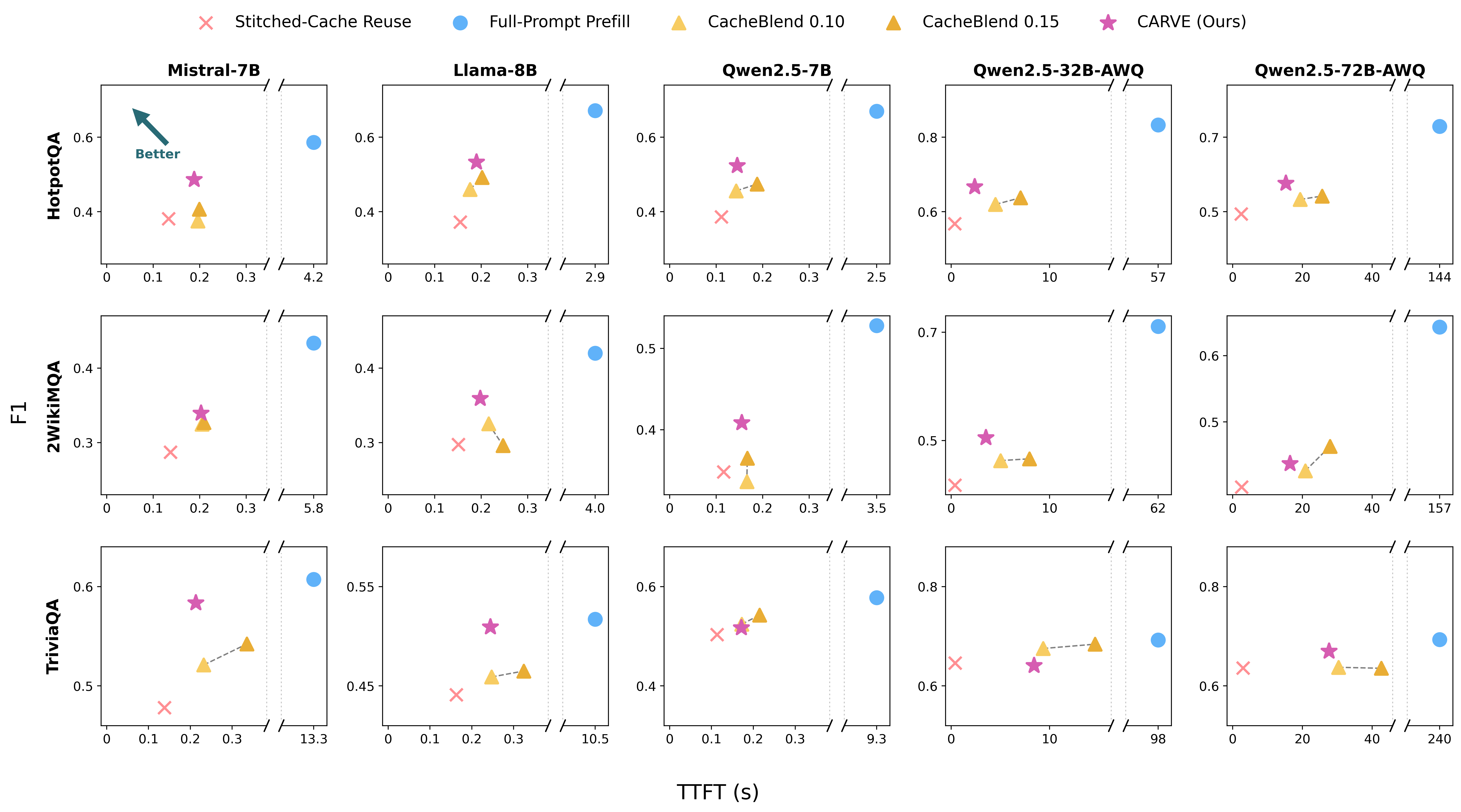}
    \caption{Quality–latency tradeoff across three datasets and five models. CARVE achieves higher answer quality than token-level selective recomputation and substantially lower TTFT than full-prompt prefill.}
    \label{fig:main-results}
\end{figure*}

\section{Evaluation}

\subsection{Experimental Setup}
\label{sec:evaluation-setup}

\paragraph{Models and hardware.}
We evaluate CARVE on five open-source LLMs: Mistral-7B-Instruct~\cite{jiang2023mistral}, Llama-8B-Instruct~\cite{dubey2024llama}, Qwen2.5-7B/32B/72B-Instruct~\cite{qwen2024qwen25}. Qwen2.5-32B-Instruct and Qwen2.5-72B-Instruct use 4-bit AWQ weight-only quantization~\cite{lin2024awq}. All experiments run on vLLM~0.8.5~\cite{kwon2023vllm} with a single NVIDIA A800 80\,GB GPU.


\paragraph{Datasets and retrieval.}
We evaluate CARVE on two multi-hop QA tasks, HotpotQA~\cite{yang2018hotpotqa} and 2WikiMQA~\cite{ho2020constructing}, open-domain QA benchmark
TriviaQA~\cite{joshi2017triviaqa}, using 200 test questions from each dataset. For every method, Qwen3-Embedding-0.6B~\cite{zhang2025qwen3embedding} retrieves the same top-10 chunks, and all methods use the same prompt format, decoding parameters, and reusable chunk caches.

\paragraph{Baselines and configurations.}
We compare CARVE against \emph{full-prompt prefill}, which recomputes the complete RAG prompt; \emph{stitched-cache reuse}, which directly concatenates chunk KV caches produced by isolated prefill; and \emph{CacheBlend}, a representative token-level selective-recomputation method. To isolate algorithmic differences, all methods run in the same vLLM runtime and use the same batching infrastructure. All KV-reuse methods additionally share the same optimized KV storage and layer-wise load--compute pipeline used by CARVE. Our CacheBlend implementation preserves its token-selection and recomputation policy. We evaluate CacheBlend at its default recomputation ratio of 0.15 and at 0.10, which approximately matches CARVE's average recomputation ratio. Unless otherwise specified, CARVE uses one activated chunk and a repair budget of two chunk pairs; the same configuration is used across datasets and models.

\paragraph{Metrics.}
We report question-answering F1~\cite{rajpurkar2016squad} for generation quality and time-to-first-token (TTFT) for serving latency. TTFT is measured from request submission to the generation of the first output token.
Additional details on chunk construction, cache collection, and method hyperparameters are provided in
Appendix~\ref{app:exp-config}.

\subsection{Overall Improvement}
\label{sec:evaluation-main}

Figure~\ref{fig:main-results} compares CARVE with stitched-cache reuse, full-prompt prefill, and CacheBlend across 15 dataset--model settings. Compared with CacheBlend-0.10, CARVE improves F1 by 4.1 points on average, with a maximum gain of 11.2 points. Against CacheBlend's default 0.15 recomputation ratio, CARVE improves F1 by 2.8 points on average, with a maximum gain of 8.0 points, while reducing TTFT by 2.9--66.2\%. Compared with full-prompt prefill, CARVE reduces TTFT by 88.5--98.4\%. 
Overall, CARVE achieves a better quality--latency trade-off by
directing recomputation toward question-relevant cross-chunk interactions.

\paragraph{More effective recomputation selection.}
CacheBlend-0.10 provides a controlled comparison of recomputation selection. The quality gains are most pronounced on the two multi-hop datasets, where answering a question often requires integrating evidence across retrieved chunks. Compared with CacheBlend-0.10, CARVE improves F1 by 6.8 points on HotpotQA and 3.5 points on 2WikiMQA, averaged across the five models. The gains remain 4.6 and 2.6 points, respectively, against CacheBlend-0.15 despite its higher recomputation ratio.

These results are consistent with CARVE's design: CARVE identifies question-relevant chunk pairs and repairs their interactions at chunk granularity, preserving coherent context and reducing semantic fragmentation from token-level selection. Position-Aware KV Scaling further mitigates distractor leakage from the remaining reused content. We isolate the contribution of these mechanisms in Section~\ref{sec:evaluation-ablation}.


\paragraph{Lower TTFT than full-prompt prefill.}
Full-prompt prefill computes the complete RAG prompt and incurs substantially higher latency. By reusing isolated-prefill KV caches and repairing only selected chunk-pair interactions, CARVE reduces TTFT by 88.5--98.4\% across the 15 dataset--model settings. The latency advantage grows with model size. 
On Qwen2.5-72B, for example, it reduces TTFT from 143.67\,s to 15.26\,s on HotpotQA, with similar reductions on 2WikiMQA and TriviaQA. These results show that CARVE preserves the latency advantage of KV-cache reuse while substantially improving answer quality over stitched-cache reuse.



\begin{figure}[tbp]
  \centering
  \includegraphics[width=0.92\linewidth]{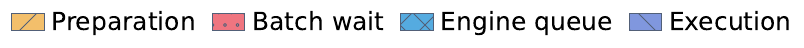}

  \begin{subfigure}[t]{0.32\linewidth}
    \centering
    \includegraphics[width=\linewidth]{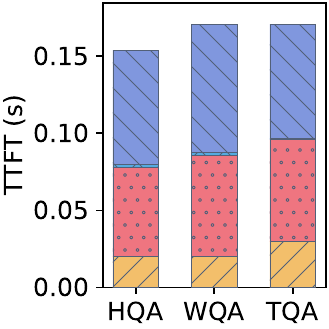}
    \caption{Qwen2.5-7B}\label{fig:evaluation_breakdown-7b}
  \end{subfigure}\hfill
  \begin{subfigure}[t]{0.32\linewidth}
    \centering
    \includegraphics[width=\linewidth]{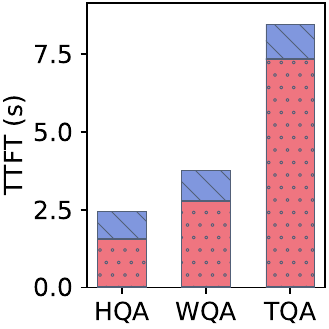}
    \caption{Qwen2.5-32B}\label{fig:evaluation_breakdown-32b}
  \end{subfigure}\hfill
  \begin{subfigure}[t]{0.32\linewidth}
    \centering
    \includegraphics[width=\linewidth]{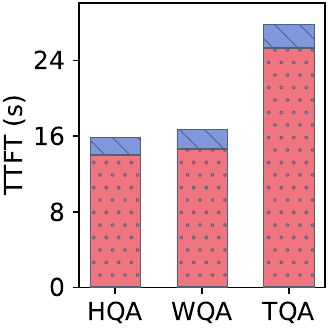}
    \caption{Qwen2.5-72B}\label{fig:evaluation_breakdown-72b}
  \end{subfigure}

  \caption{TTFT breakdown of CARVE.}
  \label{fig:breakdown}
\end{figure}

\paragraph{TTFT breakdown.}
Figure~\ref{fig:breakdown} breaks down CARVE's TTFT under the same request rate across three model sizes. CPU-side preparation contributes only a small fraction of latency and remains nearly unchanged as the model grows larger, indicating that CARVE's request preparation introduces little overhead. In contrast, larger models increase GPU execution time even under the same repair configuration. The longer per-batch service time reduces serving capacity, causing subsequent requests to spend more time waiting for GPU execution at the same arrival rate. Consequently, batch waiting becomes the dominant component for Qwen2.5-32B and Qwen2.5-72B. CARVE's non-execution overhead remains small, while TTFT at larger model sizes is primarily determined by model execution and the queueing it induces.


\begin{figure}
    \centering
    \includegraphics[width=0.99\linewidth]{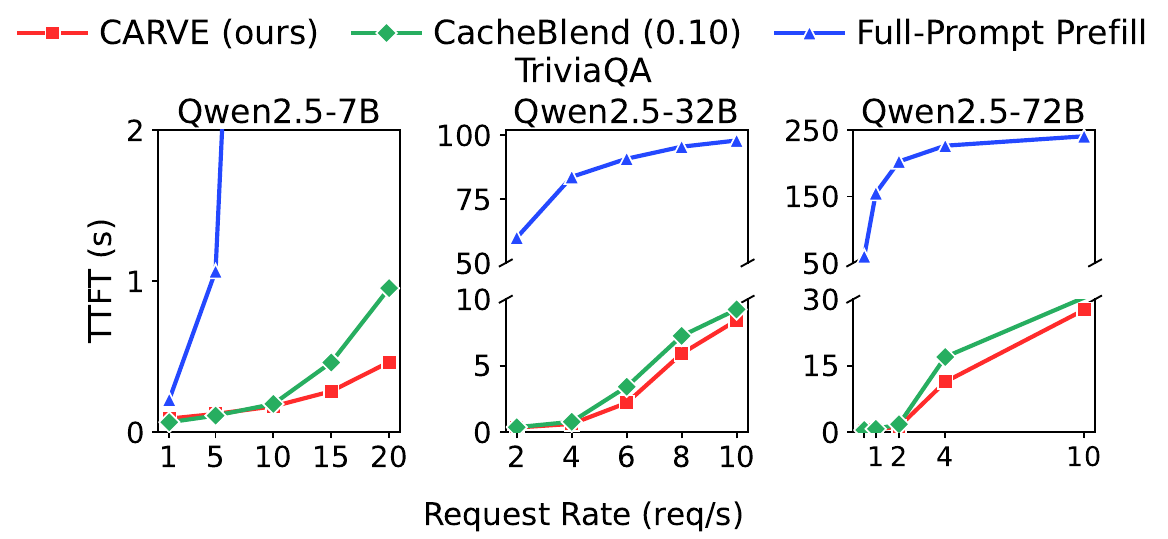}
\caption{CARVE sustains lower TTFT under increasing request rates across different model sizes.}
    \label{fig:throughput}
\end{figure}


\paragraph{Lower TTFT under increasing request rates.}
Figure~\ref{fig:throughput} compares CARVE with CacheBlend and full-prompt prefill under different request rates on TriviaQA. 
CARVE maintains lower TTFT than CacheBlend-0.10 across all three model sizes, with the gap becoming more pronounced at higher request rates. At the highest evaluated load, CARVE reduces TTFT by up to 51.3\% over CacheBlend.
At higher request rates, fuller batches improve GPU utilization and amortize per-batch overhead, which partially offsets the additional queueing and causes TTFT growth to flatten within the evaluated range. Detailed batch-size statistics are provided in Appendix~\ref{sec:batch}.

\begin{figure}
    \centering
    \includegraphics[width=\linewidth]{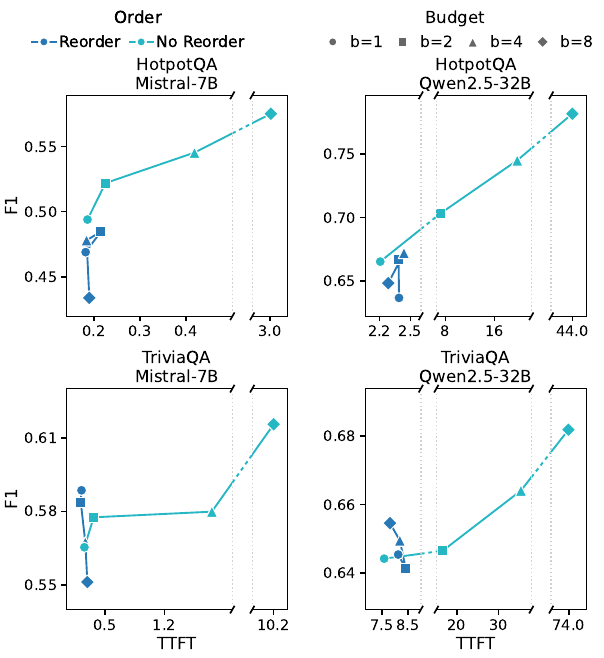}
    \caption{
Impact of repair budget and chunk reordering on answer quality and TTFT.}
    \label{fig:scalability}
\end{figure}


\begin{figure}[tbp]
  \centering
  \includegraphics[width=0.72\linewidth]{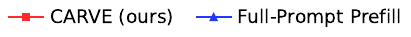}

  \begin{subfigure}[t]{0.32\linewidth}
    \centering
    \includegraphics[width=\linewidth]{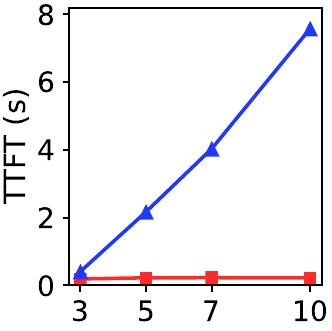}
    \caption{Number of chunks}\label{fig:chunk-a}
  \end{subfigure}\hfill
  \begin{subfigure}[t]{0.32\linewidth}
    \centering
    \includegraphics[width=\linewidth]{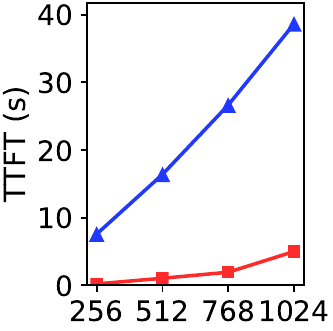}
    \caption{Chunk length}\label{fig:chunk-b}
  \end{subfigure}\hfill
  \begin{subfigure}[t]{0.32\linewidth}
    \centering
    \includegraphics[width=\linewidth]{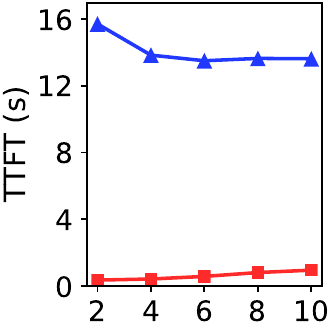}
    \caption{Batch size}\label{fig:chunk-c}
  \end{subfigure}

  \caption{TTFT scaling with the number of chunks, chunk length, and batch size.}
  \label{fig:chunk}
\end{figure}

\subsection{Scalability Analysis}
\label{sec:evaluation-scalability}

We evaluate CARVE's scalability along two dimensions: repair budget and
serving workload. We first vary the repair budget with and without chunk
reordering, and then study sensitivity to the number of retrieved chunks,
chunk length, and batch size.



\paragraph{Chunk reordering stabilizes repair latency.}
Figure~\ref{fig:scalability} varies the repair budget $b$ with and without chunk reordering. Both settings execute the same selected repair edges, but the chunk order determines which chunks become the query-side targets of those repairs. Without reordering, the original chunk order can place different chunks on the query side of different repair edges, requiring KV updates to multiple target chunks. As $b$ increases, this can improve answer quality, but rapidly increase TTFT. For example, on HotpotQA with Qwen2.5-32B, increasing $b$ from 1 to 8 raises F1 from 66.53 to 78.18, while TTFT increases from approximately 2\,s to 44\,s.

Chunk reordering instead makes multiple repair edges share a query-side chunk, reducing the number of target chunks processed by downstream FFNs. This keeps TTFT nearly insensitive to the repair budget; on the same setting, TTFT remains within 2.28--2.44\,s for $b=1$--8. The quality benefit of additional edges, however, diminishes at larger budgets: when many edges share the same target, they primarily expand its visible prefix rather than introducing additional repair targets. Consequently, small repair budgets provide a favorable operating point, retaining comparable generation quality while avoiding the rapidly increasing execution cost of the original chunk order.



\paragraph{CARVE scales efficiently with larger workloads.}
Figure~\ref{fig:chunk} varies the number of retrieved chunks, chunk length, and batch size on Mistral-7B with TriviaQA. CARVE is largely insensitive to the number of retrieved chunks: increasing the retrieval count from 3 to 10 changes TTFT only from 0.19 to 0.23\,s, whereas full-prompt prefill grows from 0.41\,s to 7.58\,s. CARVE's TTFT also increases with chunk length, but substantially more slowly than full-prompt prefill; at 1,024 tokens per chunk, CARVE remains 7.7$\times$ faster.

Increasing the batch size reveals a different scaling regime. As batch size increases from 2 to 10, CARVE's TTFT grows moderately from 0.35 to 0.95\,s and remains well below full-prompt prefill, whose TTFT stays around 14--16\,s. These results show that CARVE's latency advantage persists as both retrieval context and batch size increase.


\subsection{Ablation Study}
\label{sec:evaluation-ablation}

We evaluate the contribution of CARVE's repair mechanisms and TTFT optimizations to generation quality and TTFT, respectively.
Additional experiments on the KV-scaling configuration are provided in Appendix~\ref{sec:kv-scaling-config}.

\begin{figure}[t]
  \centering

  \begin{subfigure}{0.48\columnwidth}
    \centering
    \includegraphics[width=\linewidth]{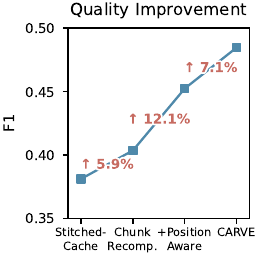}
    \caption{Quality improvement.}
    \label{fig:quality-improvement}
  \end{subfigure}
  \hfill
  \begin{subfigure}{0.48\columnwidth}
    \centering
    \includegraphics[width=\linewidth]{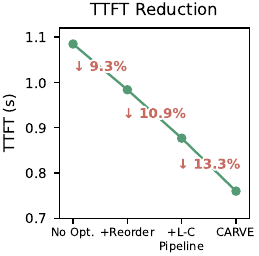}
    \caption{TTFT reduction.}
    \label{fig:ttft-reduction}
  \end{subfigure}

  \caption{Impact of cumulative system optimizations.}
  \label{fig:optimization-impact}
\end{figure}

\paragraph{Chunk-pair repair and Position-Aware KV Scaling provide complementary gains.}
\label{sec:evaluation-recompute-vscaling-ablation}

Figure~\ref{fig:quality-improvement} incrementally enables the repair mechanisms of CARVE on HotpotQA with Mistral-7B. Starting from stitched-cache reuse, chunk-pair repair improves F1 from 38.11 to 40.35. Adding Position-Aware KV-Scaling further increases F1 to 45.24, and confidence-aware relaxation raises it to 48.47. Overall, the full configuration improves F1 by 10.36 points over stitched-cache reuse.

These results are consistent with the roles of the individual mechanisms.
Chunk-pair repair preserves coherent context by repairing selected cross-chunk
interactions, mitigating semantic fragmentation. \emph{Position-Aware KV Scaling} mitigates distractor leakage from the remaining reused content, while confidence-aware relaxation avoids over-suppressing useful cached information.

\paragraph{Runtime optimizations provide cumulative TTFT reductions.}
Figure~\ref{fig:ttft-reduction} incrementally enables CARVE's TTFT optimizations on HotpotQA with Mistral-7B. Chunk reordering reduces TTFT by 9.3\% by reducing downstream FFN recomputation. Layer-level load--compute pipeline provides a further 10.9\% reduction, and preparation--execution pipeline reduces TTFT by another 13.3\%. Together, the three optimizations reduce TTFT from 1.085\,s to 0.760\,s, a 30.0\% reduction. These results demonstrate the effectiveness of CARVE's TTFT optimizations.


\section{Related Work}

\paragraph{RAG and prefix-cache reuse.}
RAG~\cite{lewis2020rag} augments generation with retrieved context, with prior
work improving retrieval, query construction, and multi-hop
reasoning~\cite{mao2020gar,trivedi2022musique}. CARVE instead focuses on the
serving path after retrieval. Existing serving systems reuse KV caches across
requests with shared prefixes: vLLM~\cite{kwon2023vllm} provides paged
KV-cache management, SGLang~\cite{zheng2023sglang} uses radix-based prefix
matching, and RAGCache~\cite{jin2024ragcache} adds prefix-aware caching and
scheduling for RAG. Such reuse remains sensitive to retrieved-chunk order,
since an early prefix mismatch prevents reuse of subsequent chunks.

\paragraph{Stitched-cache reuse and repair.}
PromptCache~\cite{gim2024promptcache} and TurboRAG~\cite{lu2024turborag} avoid prefix-order constraints through isolated prefill and request-time cache stitching, but omit cross-chunk interactions present under full-prompt prefill. CacheBlend~\cite{yao2025cacheblend} partially restores these interactions by selecting token positions using early-layer KV deviation, while InfoFlow~\cite{teng2025infoflow} uses attention information under inference-consistent RoPE geometry. ProphetKV~\cite{wang2026prophetkv} further incorporates the user query into token selection to prioritize query-relevant positions. FusionRAG~\cite{wang2026fusionrag} precomputes interactions for frequently co-occurring chunks and applies query-guided sparse attention online. These approaches improve stitched-cache reuse through token-level selection or precomputed interaction fusion.

\paragraph{Complementary context-reduction techniques.} 
KV-cache compression and eviction reduce memory or decoding cost for long-context inference~ \cite{zhang2023h2o,liu2023scissorhands,xiao2023streamingllm,cai2024pyramidkv,liu2024kivi,hooper2024kvquant}, while prompt compression reduces input length~ \cite{jiang2023llmlingua,jiang2024longllmlingua}. These techniques address complementary efficiency dimensions and are orthogonal to CARVE.

\section{Conclusion}
This paper presents CARVE, a KV-cache reuse system for efficient RAG serving.  We show that token-level selective recomputation is limited by semantic
fragmentation and distractor leakage, and does not explicitly select the task-relevant cross-chunk interactions to repair. CARVE addresses these
limitations by selecting task-relevant chunk pairs for repair and applying \emph{Position-Aware KV Scaling} to reduce the distracting influence of reused content. Across three datasets and five models, CARVE improves F1 over CacheBlend by 4.1 points on average at a comparable recomputation ratio and achieves an 8.71--62.31$\times$ TTFT speedup over full-prompt prefill. These results show that chunk-pair repair can improve the quality--latency trade-off of KV-cache reuse by restoring task-relevant cross-chunk interactions while retaining its serving efficiency.

\bibliographystyle{ACM-Reference-Format}
\bibliography{reference}

@article{shen2024towards,
  title={Towards understanding systems trade-offs in retrieval-augmented generation model inference},
  author={Shen, Michael and Umar, Muhammad and Maeng, Kiwan and Suh, G Edward and Gupta, Udit},
  journal={arXiv preprint arXiv:2412.11854},
  year={2024}
}

@article{lewis2020rag,
    title={Retrieval-augmented generation for knowledge-intensive nlp tasks},
    author={Lewis, Patrick and Perez, Ethan and Piktus, Aleksandra and Petroni, Fabio and Karpukhin, Vladimir and Goyal, Naman and K{\"u}ttler,
  Heinrich and Lewis, Mike and Yih, Wen-tau and Rockt{\"a}schel, Tim and others},
    journal={Advances in neural information processing systems},
    volume={33},
    pages={9459--9474},
    year={2020}
  }

@article{mao2020gar,
    title={Generation-augmented retrieval for open-domain question answering},
    author={Mao, Yuning and He, Pengcheng and Liu, Xiaodong and Shen, Yelong and Gao, Jianfeng and Han, Jiawei and Chen, Weizhu},
    journal={arXiv preprint arXiv:2009.08553},
    year={2020}
  }

@article{trivedi2022musique,
    title={Musique: Multihop questions via single-hop question composition},
    author={Trivedi, Harsh and Balasubramanian, Niranjan and Khot, Tushar and Sabharwal, Ashish},
    journal={Transactions of the Association for Computational Linguistics},
    volume={10},
    pages={539--554},
    year={2022}
  }

@inproceedings{kwon2023vllm,
    title={Efficient memory management for large language model serving with pagedattention},
    author={Kwon, Woosuk and Li, Zhuohan and Zhuang, Siyuan and Sheng, Ying and Zheng, Lianmin and Yu, Cody Hao and Gonzalez, Joseph and Zhang, Hao
  and Stoica, Ion},
    booktitle={Proceedings of the 29th Symposium on Operating Systems Principles},
    pages={611--626},
    year={2023}
  }

@article{zheng2023sglang,
    title={Efficiently programming large language models using sglang},
    author={Zheng, Lianmin and Yin, Liangsheng and Xie, Zhiqiang and Huang, Jeff and Sun, Chuyue and Yu, Cody Hao and Cao, Shiyi and Kozyrakis,
  Christos and Stoica, Ion and Gonzalez, Joseph E and others},
    journal={arXiv preprint arXiv:2312.07104},
    year={2023}
  }

@article{jin2024ragcache,
    title={Ragcache: Efficient knowledge caching for retrieval-augmented generation},
    author={Jin, Chao and Zhang, Zili and Jiang, Xuanlin and Liu, Fangyue and Liu, Xin and Liu, Xuanzhe and Jin, Xin},
    journal={arXiv preprint arXiv:2404.12457},
    year={2024}
  }

@misc{gim2024promptcache,
    title        = {Prompt Cache: Modular Attention Reuse for Low-Latency Inference},
    author       = {Gim, In and Chen, Guojun and Lee, Seung-seob and Sarda, Nikhil and Khandelwal, Anurag and Zhong, Lin},
    year         = {2024},
    eprint       = {2311.04934},
    archivePrefix= {arXiv},
    primaryClass = {cs.CL},
    url          = {https://arxiv.org/abs/2311.04934}
  }

@misc{lu2024turborag,
    title        = {TurboRAG: Accelerating Retrieval-Augmented Generation with Precomputed KV Caches for Chunked Text},
    author       = {Lu, Songshuo and Wang, Hua and Rong, Yutian and Chen, Zhi and Tang, Yaohua},
    year         = {2024},
    eprint       = {2410.07590},
    archivePrefix= {arXiv},
    primaryClass = {cs.CL},
    url          = {https://arxiv.org/abs/2410.07590}
  }

@inproceedings{yao2025cacheblend,
    title={CacheBlend: Fast large language model serving for RAG with cached knowledge fusion},
    author={Yao, Jiayi and Li, Hanchen and Liu, Yuhan and Ray, Siddhant and Cheng, Yihua and Zhang, Qizheng and Du, Kuntai and Lu, Shan and Jiang,
  Junchen},
    booktitle={Proceedings of the Twentieth European Conference on Computer Systems (EuroSys)},
    pages={94--109},
    year={2025}
  }

@article{teng2025infoflow,
    title={InfoFlow KV: Information-Flow-Aware KV Recomputation for Long Context},
    author={Teng, Xin and Zhang, Canyu and Zheng, Shaoyi and Zhuo, Danyang and Zhou, Tianyi and Wang, Shengjie},
    journal={arXiv preprint arXiv:2510.10114},
    year={2025}
  }

@article{wang2026fusionrag,
    title={From Prefix Cache to Fusion RAG Cache: Accelerating LLM Inference in Retrieval-Augmented Generation},
    author={Wang, Jiahao and Xie, Weiyu and Zhang, Mingxing and Zhang, Boxing and Dong, Jianwei and Zhu, Yuening and Lin, Chen and Tang, Jinqi and
  Han, Yaochen and Ai, Zhiyuan and Chen, Xianglin and Wu, Yongwei and Jiang, Congfeng},
    journal={Proceedings of the ACM on Management of Data (SIGMOD)},
    volume={4},
    number={1},
    articleno={41},
    year={2026}
  }

@article{hu2024epic,
    title={EPIC: Efficient position-independent caching for serving large language models},
    author={Hu, Junhao and Huang, Wenrui and Wang, Weidong and Wang, Haoyang and Hu, Tiancheng and Zhang, Qin and Feng, Hao and Chen, Xusheng and
  Shan, Yizhou and Xie, Tao},
    journal={arXiv preprint arXiv:2410.15332},
    year={2024}
  }

@article{zhang2023h2o,
    title={H2o: Heavy-hitter oracle for efficient generative inference of large language models},
    author={Zhang, Zhenyu and Sheng, Ying and Zhou, Tianyi and Chen, Tianlong and Zheng, Lianmin and Cai, Ruisi and Song, Zhao and Tian, Yuandong and
   Re , Christopher and Barrett, Clark and others},
    journal={Advances in Neural Information Processing Systems},
    volume={36},
    pages={34661--34710},
    year={2023}
  }

@article{liu2023scissorhands,
    title={Scissorhands: Exploiting the persistence of importance hypothesis for LLM KV cache compression at test time},
    author={Liu, Zichang and Desai, Aditya and Liao, Fangshuo and Wang, Weitao and Xie, Victor and Xu, Zhaozhuo and Kyrillidis, Anastasios and
  Shrivastava, Anshumali},
    journal={Advances in Neural Information Processing Systems},
    volume={36},
    year={2023}
  }

@article{xiao2023streamingllm,
    title={Efficient streaming language models with attention sinks},
    author={Xiao, Guangxuan and Tian, Yuandong and Chen, Beidi and Han, Song and Lewis, Mike},
    journal={arXiv preprint arXiv:2309.17453},
    year={2023}
  }

@article{cai2024pyramidkv,
    title={PyramidKV: Dynamic KV cache compression based on pyramidal information funneling},
    author={Cai, Zefan and Zhang, Yichi and Gao, Bofei and Liu, Yuliang and Li, Tianyu and Liu, Tianyu and Lu, Keming and Xiong, Wayne and Dong,
  Yansong and Hu, Junyang and others},
    journal={arXiv preprint arXiv:2406.02069},
    year={2024}
  }

@article{jiang2023llmlingua,
    title={LLMLingua: Compressing prompts for accelerated inference of large language models},
    author={Jiang, Huiqiang and Wu, Qianhui and Lin, Chin-Yew and Yang, Yuqing and Qiu, Lili},
    journal={arXiv preprint arXiv:2310.05736},
    year={2023}
  }

@article{liu2024kivi,
    title={KIVI: A tuning-free asymmetric 2bit quantization for KV cache},
    author={Liu, Zirui and Yuan, Jiayi and Jin, Hongye and Zhong, Shaochen and Xu, Zhaozhuo and Braverman, Vladimir and Chen, Beidi and Hu, Xia},
    journal={arXiv preprint arXiv:2402.02750},
    year={2024}
  }

@article{hooper2024kvquant,
    title={KVQuant: Towards 10 million context length LLM inference with KV cache quantization},
    author={Hooper, Coleman and Kim, Sehoon and Mohammadzadeh, Hiva and Mahoney, Michael W and Shao, Yakun Sophia and Keutzer, Kurt and Gholami,
  Amir},
    journal={arXiv preprint arXiv:2401.18079},
    year={2024}
  }

@article{gao2023rag,
    title={Retrieval-Augmented Generation for Large Language Models: A Survey},
    author={Gao, Yunfan and Xiong, Yun and Gao, Xinyu and Jia, Kangxiang and Pan, Jinliu and Bi, Yuxi and Dai, Yi and
  Sun, Jiawei and Wang, Meng and Wang, Haofen},
    journal={arXiv preprint arXiv:2312.10997},
    year={2023}
  }

@inproceedings{zhong2024distserve,
    title={DistServe: Disaggregating Prefill and Decoding for Goodput-optimized Large Language Model Serving},
    author={Zhong, Yinmin and Liu, Shengyu and Chen, Junda and Hu, Jianbo and Zhu, Yibo and Liu, Xuanzhe and Jin, Xin
  and Zhang, Hao},
    booktitle={Proceedings of the 18th USENIX Symposium on Operating Systems Design and Implementation (OSDI)},
    year={2024}
  }

@inproceedings{yang2018hotpotqa,
    title={HotpotQA: A Dataset for Diverse, Explainable Multi-hop Question Answering},
    author={Yang, Zhilin and Qi, Peng and Zhang, Saizheng and Bengio, Yoshua and Cohen, William W. and Salakhutdinov,
  Ruslan and Manning, Christopher D.},
    booktitle={Proceedings of the Conference on Empirical Methods in Natural Language Processing (EMNLP)},
    year={2018}
  }

@inproceedings{joshi2017triviaqa,
    title={TriviaQA: A Large Scale Distantly Supervised Challenge Dataset for Reading Comprehension},
    author={Joshi, Mandar and Choi, Eunsol and Weld, Daniel S. and Zettlemoyer, Luke},
    booktitle={Proceedings of the 55th Annual Meeting of the Association for Computational Linguistics (ACL)},
    year={2017}
  }

@article{pope2023efficiently,
  title={Efficiently scaling transformer inference},
  author={Pope, Reiner and Douglas, Sholto and Chowdhery, Aakanksha and Devlin, Jacob and Bradbury, James and Heek, Jonathan and Xiao, Kefan and Agrawal, Shivani and Dean, Jeff},
  journal={Proceedings of machine learning and systems},
  volume={5},
  pages={606--624},
  year={2023}
}

@article{jiang2023mistral,
  title={Mistral 7B},
  author={Jiang, Albert Q. and Sablayrolles, Alexandre and Mensch, Arthur and Bamford, Chris and Chaplot, Devendra Singh and de las Casas, Diego and Bressand, Florian and Lengyel, Gianna and Lample, Guillaume and Saulnier, Lucile and Lavaud, L{\'e}lio Renard and Lachaux, Marie-Anne and Stock, Pierre and Le Scao, Teven and Lavril, Thibaut and Wang, Thomas and Lacroix, Timoth{\'e}e and El Sayed, William},
  journal={arXiv preprint arXiv:2310.06825},
  year={2023}
}

@article{dubey2024llama,
  title={The Llama 3 Herd of Models},
  author={Grattafiori, Aaron and Dubey, Abhimanyu and Jauhri, Abhinav and Pandey, Abhinav and Kadian, Abhishek and Al-Dahle, Ahmad and Letman, Aiesha and Mathur, Akhil and Schelten, Alan and Vaughan, Alex and Yang, Amy and Fan, Angela and others},
  journal={arXiv preprint arXiv:2407.21783},
  year={2024}
}

@article{qwen2024qwen25,
  title={Qwen2.5 Technical Report},
  author={Qwen and Yang, An and Yang, Baosong and Zhang, Beichen and Hui, Binyuan and Zheng, Bo and Yu, Bowen and Li, Chengyuan and Liu, Dayiheng and Huang, Fei and Wei, Haoran and Lin, Huan and Yang, Jian and Tu, Jianhong and Zhang, Jianwei and Yang, Jianxin and Yang, Jiaxi and Lin, Junyang and others},
  journal={arXiv preprint arXiv:2412.15115},
  year={2024}
}

@inproceedings{lin2024awq,
  title={AWQ: Activation-aware Weight Quantization for On-Device LLM Compression and Acceleration},
  author={Lin, Ji and Tang, Jiaming and Tang, Haotian and Yang, Shang and Chen, Wei-Ming and Wang, Wei-Chen and Xiao, Guangxuan and Dang, Xingyu and Gan, Chuang and Han, Song},
  booktitle={Proceedings of Machine Learning and Systems},
  volume={6},
  pages={87--100},
  year={2024}
}

@article{zhang2025qwen3embedding,
title={Qwen3 Embedding: Advancing Text Embedding and Reranking Through Foundation Models},
author={Zhang, Yanzhao and Li, Mingxin and Long, Dingkun and Zhang, Xin and Lin, Huan and Yang, Baosong and Xie, Pengjun and Yang, An and Liu, Dayiheng and Lin, Junyang and Huang, Fei and Zhou, Jingren},
journal={arXiv preprint arXiv:2506.05176},
year={2025}
}

@inproceedings{rajpurkar2016squad,
  title={SQuAD: 100,000+ Questions for Machine Comprehension of Text},
  author={Rajpurkar, Pranav and Zhang, Jian and Lopyrev, Konstantin and Liang, Percy},
  booktitle={Proceedings of the 2016 Conference on Empirical Methods in Natural Language Processing},
  pages={2383--2392},
  year={2016}
}

@inproceedings{jiang2024longllmlingua,
  title={{LongLLMLingua}: Accelerating and Enhancing {LLMs} in Long Context Scenarios via Prompt Compression},
  author={Jiang, Huiqiang and Wu, Qianhui and Luo, Xufang and Li, Dongsheng and Lin, Chin-Yew and Yang, Yuqing and Qiu, Lili},
  booktitle={Proceedings of the 62nd Annual Meeting of the Association for Computational Linguistics (Volume 1: Long Papers)},
  pages={1658--1677},
  year={2024}

}

@inproceedings{shiLLmdistracted,
author = {Shi, Freda and Chen, Xinyun and Misra, Kanishka and Scales, Nathan and Dohan, David and Chi, Ed and Sch\"{a}rli, Nathanael and Zhou, Denny},
title = {Large language models can be easily distracted by irrelevant context},
year = {2023},
publisher = {JMLR.org},
booktitle = {Proceedings of the 40th International Conference on Machine Learning},
series = {ICML'23}
}

@article{wang2026prophetkv,
  title={ProphetKV: User-Query-Driven Selective Recomputation for Efficient KV Cache Reuse in Retrieval-Augmented Generation},
  author={Wang, Shihao and Chen, Jiahao and Pan, Yanqi and Huang, Hao and Hao, Yichen and Zou, Xiangyu and Xia, Wen and Zhang, Wentao and Qiu, Chongyang and Wang, Pengfei},
  journal={arXiv preprint arXiv:2602.02579},
  year={2026}
}

@inproceedings{ho2020constructing,
  title={Constructing a multi-hop qa dataset for comprehensive evaluation of reasoning steps},
  author={Ho, Xanh and Nguyen, Anh-Khoa Duong and Sugawara, Saku and Aizawa, Akiko},
  booktitle={Proceedings of the 28th International Conference on Computational Linguistics},
  pages={6609--6625},
  year={2020}
}
\clearpage
\appendix
\section{Quantitative Analysis of Repair Granularity}
\label{sec:appendix-granularity}
\subsection{Within-chunk consistency}
\begin{figure}
    \centering
    \includegraphics[width=\linewidth]{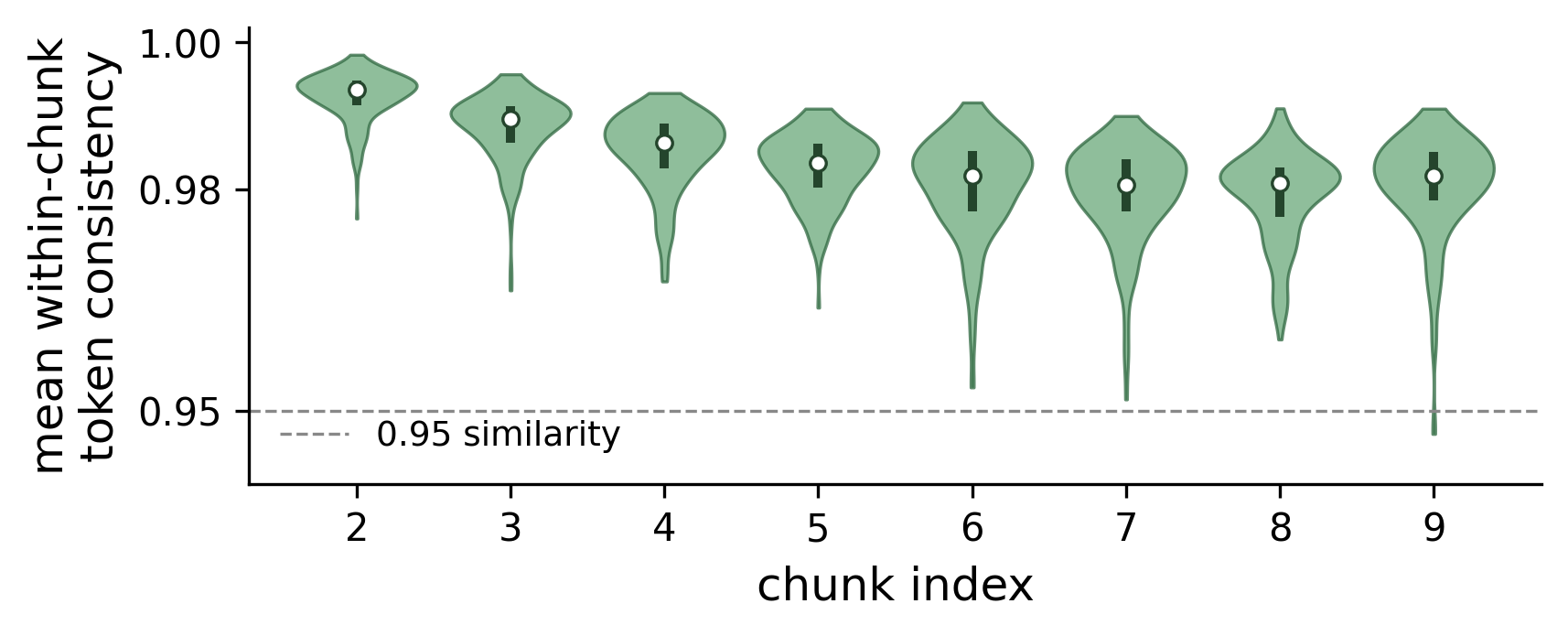}
    \caption{Within-chunk token consistency. Each violin shows the distribution of the mean
within-chunk token similarity for each source chunk index over 200 HotpotQA samples.}
    \label{fig:violin_token}
\end{figure}

For each token $i$ in query chunk $C_a$, we define its normalized attention-mass profile over preceding chunks as
\begin{equation}
\widetilde{\mathbf{m}}_i
=
[\widetilde{M}_{i,1}, \ldots, \widetilde{M}_{i,a-1}].
\end{equation}
We then use the mean profile within the chunk as the reference:
\begin{equation}
\overline{\mathbf{m}}_a
=
\frac{1}{|C_a|}
\sum_{i \in C_a}
\widetilde{\mathbf{m}}_i.
\end{equation}
The \textit{token-consistency score} of chunk $C_a$ is defined as the average cosine similarity between each token's profile and the chunk mean:
\begin{equation}
S_a
=
\frac{1}{|C_a|}
\sum_{i \in C_a}
\cos
\left(
\widetilde{\mathbf{m}}_i,
\overline{\mathbf{m}}_a
\right).
\end{equation}
Figure~\ref{fig:violin_token} shows that the token-consistency score exceeds $0.95$ for nearly all chunks, indicating highly consistent attention-mass patterns within each chunk.

\subsection{Across-pair variation}
\begin{figure}
    \centering
    \includegraphics[width=\linewidth]{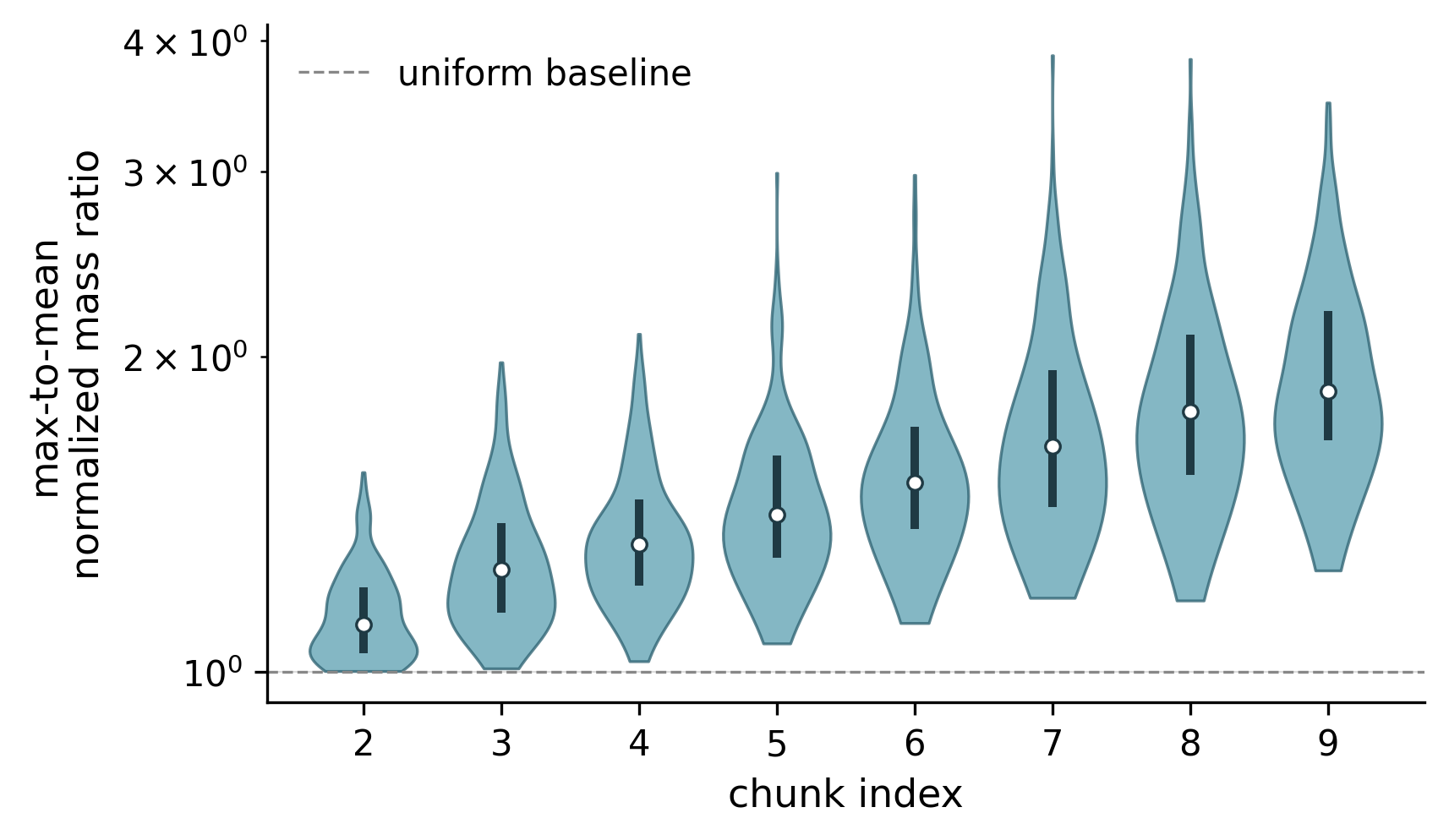}
    \caption{Distribution of cross-chunk normalized mass across 200 HotpotQA questions. 
    The y-axis reports the ratio between the maximum and mean normalized mass assigned to its preceding chunks. 
    The dashed line indicates a uniform distribution.
    }
    \label{fig:insight_violin}
\end{figure}

For each chunk $C_a$, we examine the aggregated attention mass $\widetilde{M}_{a,b}$ over all preceding chunks $C_b$, $b<a$, and compute the ratio between its maximum and mean values. Figure~\ref{fig:insight_violin} shows that this ratio generally increases as more preceding chunks become visible, indicating increasingly non-uniform attention allocation across chunk pairs. This variation supports representing cross-chunk interactions at the chunk-pair granularity.

\section{Confidence-Aware Relaxation}
\label{sec:confidence-relaxation}

Position-aware scaling may suppress useful reused information when the repair
plan misses task-relevant interactions. CARVE therefore relaxes the base
scaling factor when the activation decision is uncertain. In our default
configuration, CARVE activates one anchor chunk. Let
$c^\star=\arg\max_c A(c)$ denote this chunk, where $A(c)$ is the activation
score defined in \S\ref{sec:planner-twostep}. We measure its prominence
relative to the remaining chunks as
\begin{equation}
P =
\frac{
A(c^\star)
-
\operatorname{mean}_{c \neq c^\star} A(c)
}{
\operatorname{std}_{c \neq c^\star} A(c) + \epsilon
}.
\label{eq:appendix-prominence}
\end{equation}
A larger $P$ indicates that the activated chunk is more clearly separated from
the remaining chunks.

We map the prominence score to a confidence coefficient
\begin{equation}
\beta(P;\tau)=
\begin{cases}
0, & P \leq 0,\\
P/\tau, & 0 < P < \tau,\\
1, & P \geq \tau.
\end{cases}
\label{eq:appendix-confidence-coefficient}
\end{equation}
Let $s_i^{\mathrm{PA}}$ denote the base position-aware scaling factor for chunk
$C_i$. The applied factor is
\begin{equation}
\alpha_i =
\max\left(
s_i^{\mathrm{PA}},
\beta(P;\tau)s_i^{\mathrm{PA}}
+
\left(1-\beta(P;\tau)\right)\alpha_{\max}
\right).
\label{eq:appendix-confidence-aware-alpha}
\end{equation}
Thus, high-confidence activation preserves the position-aware factor, whereas
lower confidence moves the applied factor toward $\alpha_{\max}$ and reduces
the attenuation of reused content. In the default confidence-aware
configuration, we set $\tau=3$ and $\alpha_{\max}=1.0$.

\begin{figure*}[t]
    \centering
    \includegraphics[width=0.9\textwidth]{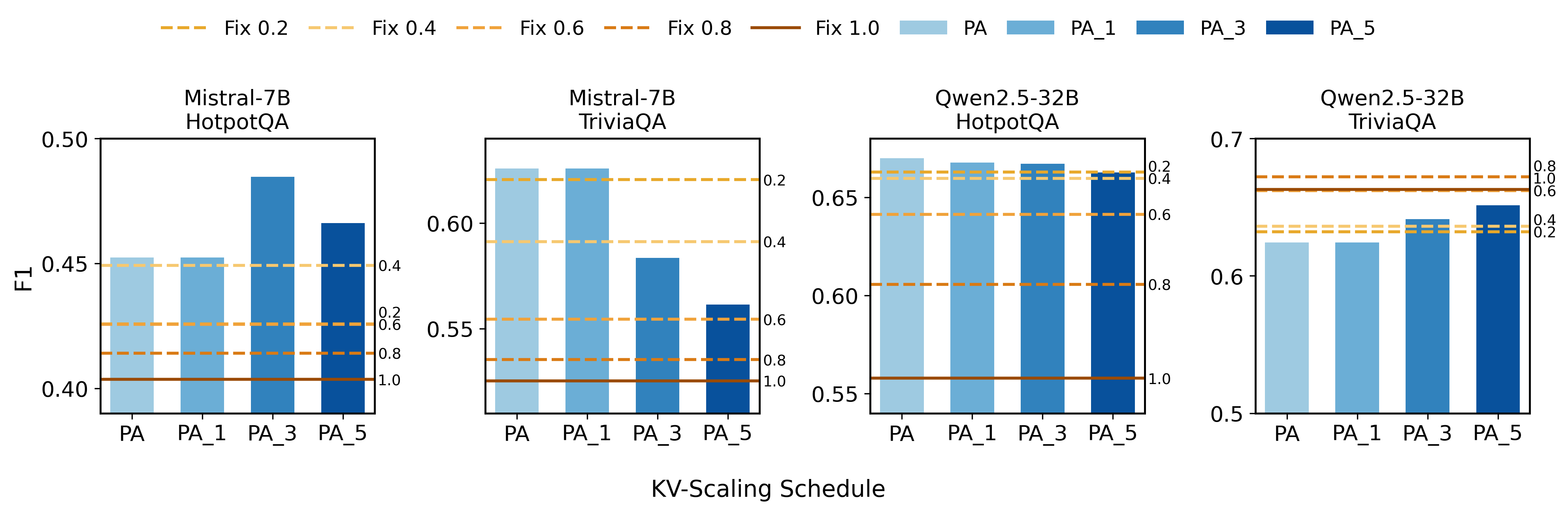}
    \caption{
KV-Scaling schedule ablation. Bars show Position-Aware KV Scaling (PA) and its confidence-aware variants PA\_Y with thresholds $Y\in\{1,3,5\}$. Horizontal lines show fixed global scaling factors in$\{0.2,0.4,0.6,0.8,1.0\}$.
}
\label{fig:vscaling-ablation}

\end{figure*}

\section{Detailed Experimental Configuration}
\label{app:exp-config}

This section provides additional experimental details omitted from \S\ref{sec:evaluation-setup}, including chunk construction, cache collection, and method hyperparameters.

\paragraph{Chunk construction.}
For HotpotQA and 2WikiMQA, we preserve the context units provided by the
datasets and treat each unit as one reusable chunk, with a maximum chunk
length of 1,024 tokens. The resulting mean chunk lengths are 133.4 tokens for
HotpotQA and 109.8 tokens for 2WikiMQA. For TriviaQA, we split retrieved
documents into chunks of at most 256 tokens.

\paragraph{Cache collection.}
To construct reusable KV caches, each chunk is prefilled in isolation together
with the shared instruction prefix, and only the KV states corresponding to
the chunk itself are retained. The same cached chunks are reused across all
KV-reuse methods.


\paragraph{CARVE hyperparameters.}
The activation score combines entity similarity and retrieval relevance with
$\lambda=0.9$. In the default confidence-aware configuration, CARVE uses
$\tau=3$ and $\alpha_{\max}=1.0$ for confidence-aware relaxation. These
hyperparameters are fixed across datasets and model sizes unless explicitly
varied.

\begin{figure}
    \centering
    \includegraphics[width=0.98\linewidth]{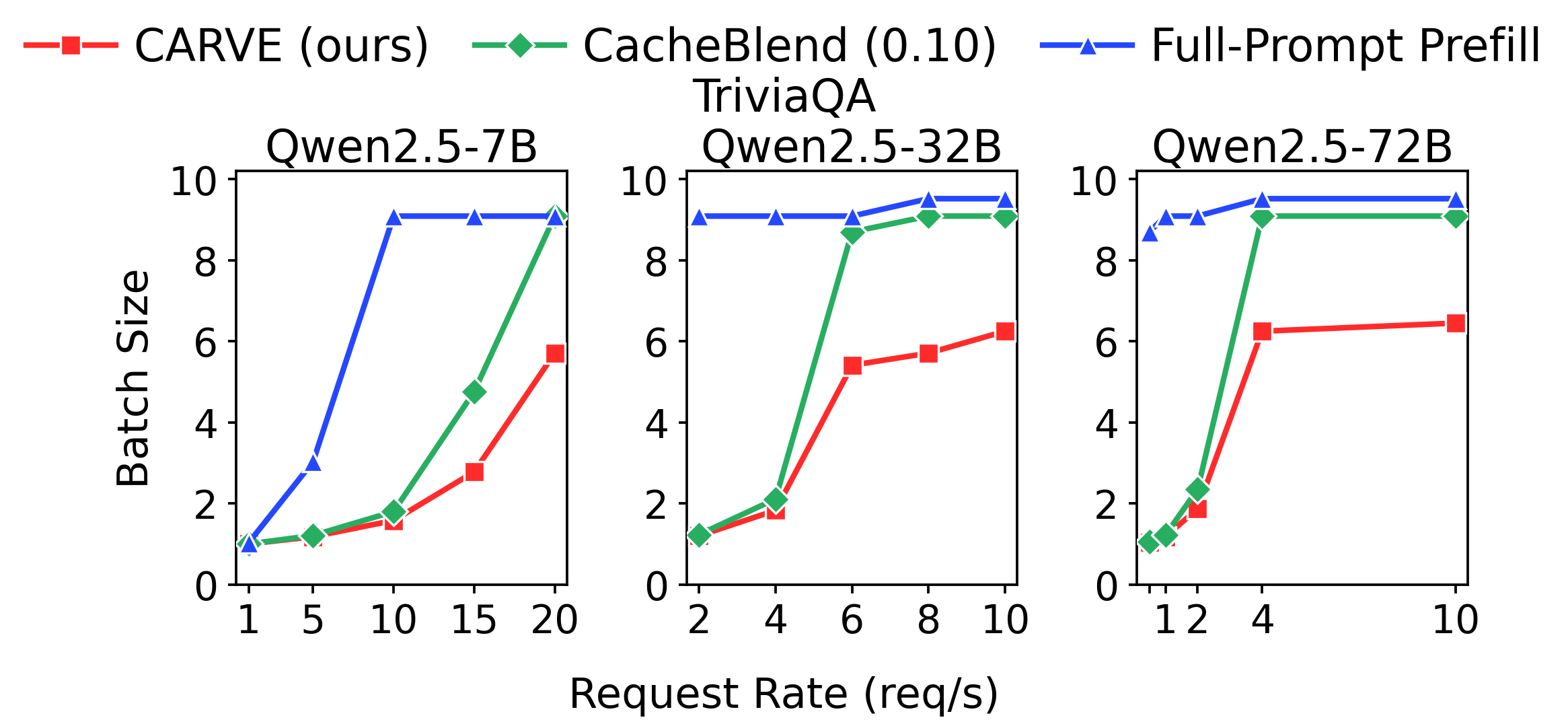}
\caption{CARVE sustains lower TTFT under increasing request rates across different model sizes.}
    \label{fig:batchsize}
\end{figure}

\section{Batch occupancy under load.}
\label{sec:batch}
To explain the flattening of TTFT growth at higher request rates, we examine under the same request-rate sweep as in
Figure~\ref{fig:throughput}. Figure~\ref{fig:batchsize} shows that CARVE's average batch size increases consistently with request rate, from approximately 1 at low load to 5.7, 6.2, and 6.4 for Qwen2.5-7B, Qwen2.5-32B, and Qwen2.5-72B, respectively, at their highest evaluated request rates, with a maximum batch size of 10. Increased batch occupancy improves GPU utilization and amortizes per-batch overhead, partially offsetting additional queueing and contributing to the flattening of TTFT growth observed in Figure~\ref{fig:throughput}.

CacheBlend and full-prompt prefill reach larger batches at lower request rates because their longer execution times cause requests to accumulate more quickly. Thus, larger batch sizes do not by themselves indicate lower serving latency. Instead, batching partially amortizes execution cost as request rate increases.

\section{Choosing the KV-scaling configuration.}
\label{sec:kv-scaling-config}



Figure~\ref{fig:vscaling-ablation} compares different scaling schedules for reused $V$ vectors, including fixed global coefficients, Position-Aware KV Scaling, and its confidence-aware variants.

The fixed-coefficient results show that the preferred global coefficient varies across model--dataset settings. For example, Mistral-7B on TriviaQA performs best with a coefficient of $0.2$, whereas Mistral-7B on HotpotQA prefers $0.4$. Position-Aware KV Scaling avoids such workload-specific tuning while achieving competitive F1 across the evaluated settings, supporting chunk position as a lightweight signal for adapting the scaling factor.

Confidence-aware relaxation can further improve position-aware scaling when the activation decision is uncertain, although its effect varies across settings. We choose \(\tau=3\) as the default because it provides consistently strong F1 across the evaluated settings, and use this configuration in the main experiments.

\end{document}